\RequirePackage[T1]{fontenc}
\documentclass[conference]{IEEEtran}
\IEEEoverridecommandlockouts

\usepackage[T1]{fontenc}
\usepackage{amsmath,amssymb,amsthm}
\usepackage{booktabs}
\usepackage{array}
\usepackage{graphicx}
\usepackage{xcolor}
\usepackage[numbers,sort&compress]{natbib}
\usepackage{hyperref}
\hypersetup{hidelinks}
\usepackage{cleveref}
\usepackage{tikz}
\usetikzlibrary{positioning,arrows.meta,fit,backgrounds}

\makeatletter
\def\paragraph{\@startsection{paragraph}{4}{2\parindent}{0ex plus 0.1ex minus 0.1ex}%
{0ex}{\normalfont\normalsize\itshape\let\@IEEEsectpunct\space}}%
\makeatother

\newcommand{\amx}{AutoModelX}

\providecommand{\definitionname}{Definition}
\providecommand{\propositionname}{Proposition}
\theoremstyle{definition}
\newtheorem{definition}{\definitionname}
\theoremstyle{plain}

\AddToHook{env/definition/begin}{\crefalias{section}{definition}}
\AddToHook{env/proposition/begin}{\crefalias{section}{proposition}}

\usetikzlibrary{calc,shapes.geometric,decorations.pathreplacing,patterns}
\usepackage{fontawesome5}

\definecolor{oiBlue}{HTML}{0072B2}
\definecolor{oiSky}{HTML}{56B4E9}
\definecolor{oiGreen}{HTML}{009E73}
\definecolor{oiVerm}{HTML}{D55E00}
\definecolor{oiOrange}{HTML}{E69F00}
\definecolor{oiYellow}{HTML}{F0E442}
\definecolor{oiPurple}{HTML}{CC79A7}
\colorlet{agentC}{oiBlue}
\colorlet{codeC}{black!70}
\colorlet{storeC}{oiOrange!80!black}
\colorlet{admitC}{oiGreen!85!black}
\colorlet{rejectC}{oiVerm}
\colorlet{noneC}{black!45}

\tikzset{
  fig/.style={font=\footnotesize, line width=0.6pt, >={Stealth[length=1.6mm]}},
  sub/.style={font=\scriptsize},
  agentbox/.style={draw=agentC, fill=oiSky!14, rounded corners=2.5pt, align=center, inner sep=2.5pt},
  codebox/.style={draw=codeC, fill=black!7, align=center, inner sep=2.5pt},
  storebox/.style={draw=storeC, fill=oiYellow!16, rounded corners=4pt, align=left, inner sep=3pt},
  inputbox/.style={draw=black!55, fill=white, align=center, inner sep=2.5pt},
  rulebox/.style={draw=admitC, fill=white, line width=1.4pt, align=center, inner sep=2.5pt},
  basebox/.style={draw=admitC, double, double distance=0.9pt, fill=oiGreen!10, align=center, inner sep=2.5pt},
  agentlane/.style={fill=oiSky!9, draw=oiSky!60, rounded corners=4pt},
  codelane/.style={fill=black!4, draw=black!30, rounded corners=4pt},
  storelane/.style={fill=oiYellow!9, draw=oiOrange!45, rounded corners=4pt},
  inputlane/.style={fill=white, draw=black!35, dashed, rounded corners=4pt},
  lanelabel/.style={font=\scriptsize\itshape, text=black!65, inner sep=1.5pt},
  flow/.style={->, line width=0.75pt},
  merge/.style={->, line width=1.5pt, draw=admitC},
  back/.style={->, dashed},
  info/.style={->, dotted, line width=0.9pt},
  badge/.style={circle, fill=black!85, text=white, font=\sffamily\bfseries\fontsize{5.5}{6}\selectfont, inner sep=0pt, minimum size=3.1mm},
  st/.style={minimum size=2.4mm, inner sep=0pt},
  st-accept/.style={st, circle, draw=admitC, fill=admitC},
  st-measured/.style={st, circle, draw=admitC, fill=white, line width=0.9pt},
  st-reject/.style={st, circle, draw=rejectC, fill=white, line width=0.7pt,
    path picture={\draw[rejectC, line width=0.7pt]
      ([shift={(0.45mm,0.45mm)}]path picture bounding box.south west)--([shift={(-0.45mm,-0.45mm)}]path picture bounding box.north east)
      ([shift={(0.45mm,-0.45mm)}]path picture bounding box.north west)--([shift={(-0.45mm,0.45mm)}]path picture bounding box.south east);}},
  st-none/.style={st, circle, draw=noneC, fill=black!15},
}

\title{AutoModelX: Long-Horizon AutoResearch\\ for Industrial Machine Learning}

\author{
\IEEEauthorblockN{
Weipeng Lu$^{*}$, Yuhao Yang$^{*}$, Hao Cai$^{*}$, Wei Ma, Jing Li, Wenji Chen, Yabo Yang, Fanyu Jiang, Xinsheng Luo,\\
Jian Chen, Zhaopeng Li, Xiao Yuan, Xuepei Zhang, Xiaodong Chen, Lin Liu, Hanmeng Liu, Xuewu Jiao$^{\dagger}$
}
\IEEEauthorblockA{\normalfont
Baidu Inc.\\
Beijing, China
}
\thanks{$^{*}$Equal contribution. $^{\dagger}$Corresponding author.}
}

\begin{document}
\maketitle

\begin{abstract}
Industrial machine learning requires long-horizon AutoResearch under costly experiments, delayed and multi-fidelity feedback, and competing business objectives.
We propose \amx{}, a long-horizon AutoResearch
framework that decouples fast exploration from asynchronous
staged verification. \amx{} combines multi-expert proposal
generation and cross-review to allocate experimental
resources, multi-level admission
under explicit task contracts, and diagnostic reflection,
hierarchical experience memory, and recoverable execution
to sustain long-horizon research.
On a public fixed-time language modelling task, \amx{}
surpassed the baseline's best recorded result in less
than one third of the recorded search rounds.
In a 150-round industrial search, it reduced training
time by 68.0\% under a strict accuracy guardrail.
In an industrial advertising system, models optimised
by \amx{} improved the online core business metric by
2.03\% in candidate generation and the online efficiency
metric by 85.7\% and 6.4\% across two industry verticals
in conversion-value modelling.
These results demonstrate the practical value of
coordinating efficient exploration, staged verification,
and persistent experience in industrial AutoResearch.
\end{abstract}

\section{Introduction}
\label{sec:intro}

\begin{figure*}[t]
\centering
\includegraphics[width=0.88\linewidth]{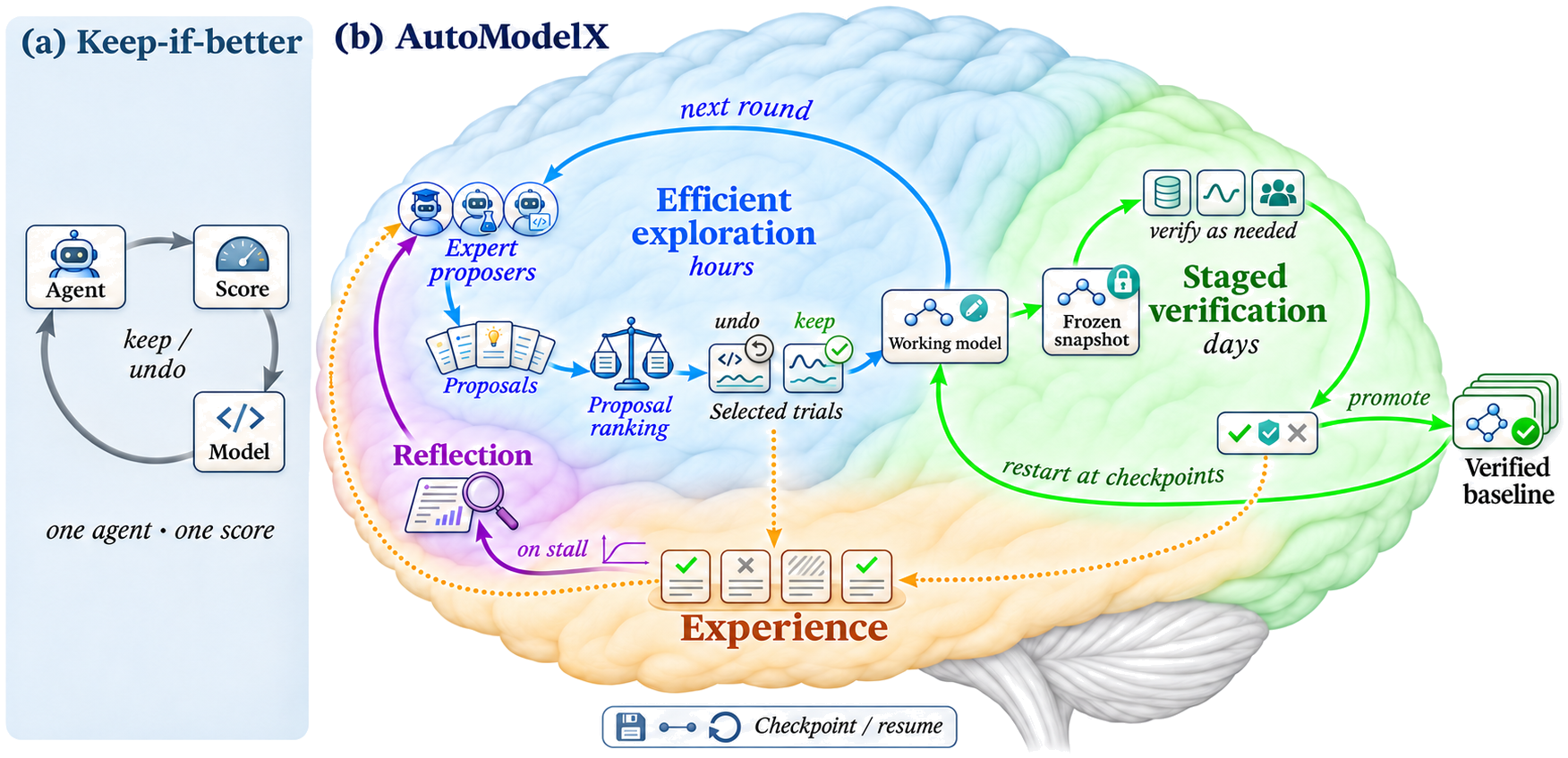}
\caption{Conceptual overview of \amx{} as an extension of the keep-if-better loop. (a)~A single agent uses one score to keep or undo a change. (b)~\amx{} decouples efficient exploration from staged verification: expert proposal agents and ranking allocate trials on the working model, exploration checkpoints freeze snapshots for verification and promotion to the verified baseline, and persistent experience plus reflection guide subsequent rounds.}
\label{fig:cycles}
\end{figure*}

LLM agents can now carry out machine-learning research end to end---formulating hypotheses, editing code, launching training and iterating on results~\cite{lu2024aiscientist,yamada2025aiscientistv2,jiang2025aide,karpathy2026autoresearch}. This direction is often called AutoResearch~\cite{karpathy2026autoresearch,tie2026autoresearchai}, within the broader landscape of self-evolving and recursively self-improving systems~\cite{zhang2025dgm,hu2024adas,gao2025selfevolvingsurvey,ren2026selfimprovementsurvey,duan2026lastai}. Most progress has been demonstrated on automatically scored benchmarks and program-evolution tasks: MLE-bench and MLAgentBench evaluate executable machine-learning experimentation~\cite{chan2024mlebench,huang2024mlagentbench}; AIDE and AIRA search over candidate code improvements, and the AI Scientist automates idea generation through paper writing~\cite{jiang2025aide,toledo2025aira,lu2024aiscientist,yamada2025aiscientistv2}; FunSearch, AlphaEvolve and ShinkaEvolve use evaluator scores for program evolution, while AlphaResearch combines execution-based verification with simulated peer review~\cite{romeraparedes2024funsearch,novikov2025alphaevolve,lange2025shinkaevolve,yu2025alpharesearch}. In a minimal loop, an agent edits a training file under a fixed budget and keeps the edit when a validation metric improves~\cite{karpathy2026autoresearch} (\Cref{fig:cycles}a), so one repeatable score both defines the objective and decides retention.

Industrial machine learning iterates under a different contract. Ranking and retrieval models in advertising and recommendation evolve through sequential code changes trained on large-scale logs, screened offline across competing business metrics and confirmed by online controlled experiments~\cite{kohavi2013largescale,kohavi2020trustworthy}. Each retained change becomes the base for later iterations and a launch candidate. AutoResearch can reduce the manual effort in this loop; recent systems have targeted the model behind an agent~\cite{novikov2025alphaevolve}, the harness around a model~\cite{lee2026metaharness}, and industrial recommendation models~\cite{agentx2026,nova2026,pear2026,agentxmodel2026,autorecsys2026}. Yet offline evaluation remains a proxy for business impact, fast checks consume hours of training, higher-confidence validation may return days later. An industrial system must therefore allocate scarce experiment budgets, reconcile feedback with different confidence levels, and sustain a search over days.

\paragraph{Characteristics of industrial research.}
Compared with benchmark tasks, industrial model optimization has three defining characteristics:
\begin{itemize}
\item \emph{Expensive, multi-objective experiments.} A training trial consumes hours on multiple accelerators, requiring selective allocation of the experimental budget~\cite{jiang2025aide,novikov2025alphaevolve}. A launchable change must also satisfy competing business metrics; optimizing one proxy can separate the measured objective from the intended outcome~\cite{manheim2018goodhart,krakovna2020specgaming}.
\item \emph{Staged feedback.} Online A/B tests provide the highest-confidence business evidence but are slow and carry revenue risk. Industrial workflows therefore use progressively stronger stages---offline evaluation, traffic simulation, small-traffic online tests and gradual rollout~\cite{kohavi2020trustworthy}---where later stages return stronger evidence at higher latency.
\item \emph{Long horizon.} Research spans days and dozens of rounds. Their growing records must be consolidated into useful experience; stalled directions require bottleneck diagnosis and new research directions; and cluster outages, timeouts and broken measurements require exit reasons and recoverable execution.
\end{itemize}

To meet these requirements, we build \amx{}, a long-horizon AutoResearch system for industrial machine learning. Extending staged verification in recent industrial systems~\cite{agentx2026,nova2026,pear2026}, \amx{} ties state-update authority to feedback confidence: fast evaluation guides exploration on a working branch $W$, while the verified baseline $\mathcal{B}$ changes only after staged verification (\Cref{fig:cycles}b). This separation lets exploration continue while staged verification is in flight and turns rejected or interrupted rounds into experience for later proposals.

\paragraph{Approach.}
\amx{} coordinates three parts (\Cref{fig:cycles}b):
\begin{itemize}
\item \emph{Efficient exploration.} Proposal agents formulate falsifiable hypotheses from prior experience and retrieved knowledge. In judge mode, several different proposal agents generate candidates in parallel and a panel of judges ranks them, so only the top-$k$ candidates consume trial budgets.
\item \emph{Multi-level admission.} Each level has a task contract specifying the primary metric, minimum gain, guardrails and promotion conditions~\cite{kohavi2020trustworthy}. Fast evaluation admits measured improvements to working branch $W$; accumulated gains are frozen into a versioned snapshot for asynchronous staged verification, and $\mathcal{B}$ advances only after protocol and parent-version checks.
\item \emph{Long-horizon operation.} Hierarchical memory preserves within-round details, exposes a compact cross-round view indexed by a strategy tree and reuses cross-task knowledge through an optional wiki. Reflection diagnoses code or measurement bottlenecks and triggers targeted retrieval, while a recoverable harness maintains explicit state and recovery paths.
\end{itemize}

This paper makes the following contributions.
\begin{enumerate}
    \item \textit{Problem formulation.}
    We formulate industrial AutoResearch as a long-horizon search under costly experiments, competing objectives and delayed, multi-level feedback.
    We formalise task contracts and distinguish the authority of different verification levels over exploration and verified baseline updates.

    \item \textit{The AutoModelX system.}
    We design and build \amx{}, a long-horizon AutoResearch framework that decouples fast exploration from asynchronous staged verification.
    It combines multi-expert proposal generation and cross-review for efficient trial allocation, deterministic multi-level admission for version-consistent baseline promotion, and hierarchical experience memory, diagnostic reflection and a recoverable execution harness for sustained autonomous exploration.

    \item \textit{Empirical evaluation.}
    We evaluate \amx{} on public benchmarks and industrial tasks, examining exploration efficiency, component effectiveness and staged verification.
    On a public language modelling task, \amx{} surpasses the baseline's best recorded result at Round 22, compared with approximately Round 74 for the baseline.
    A 150-round industrial search further illustrates recovery from prolonged stalls and achieves a 68\% reduction in daily training time under a strict accuracy guardrail.

    \item \textit{Production deployment.}
    We demonstrate the practical value of \amx{} through production deployments in an industrial advertising system.
    \amx{}-optimised models pass online A/B tests and launch reviews, improving the core business metric by 2.03\% in candidate generation and online efficiency by 85.7\% and 6.4\% across two industry verticals in conversion-value modelling.
\end{enumerate}
\section{Problem Formulation}
\label{sec:formulation}

We formulate industrial model improvement as a sequence of code trials governed by a fixed task contract.

\begin{figure*}[!t]
\centering
\resizebox{0.90\textwidth}{!}{\input{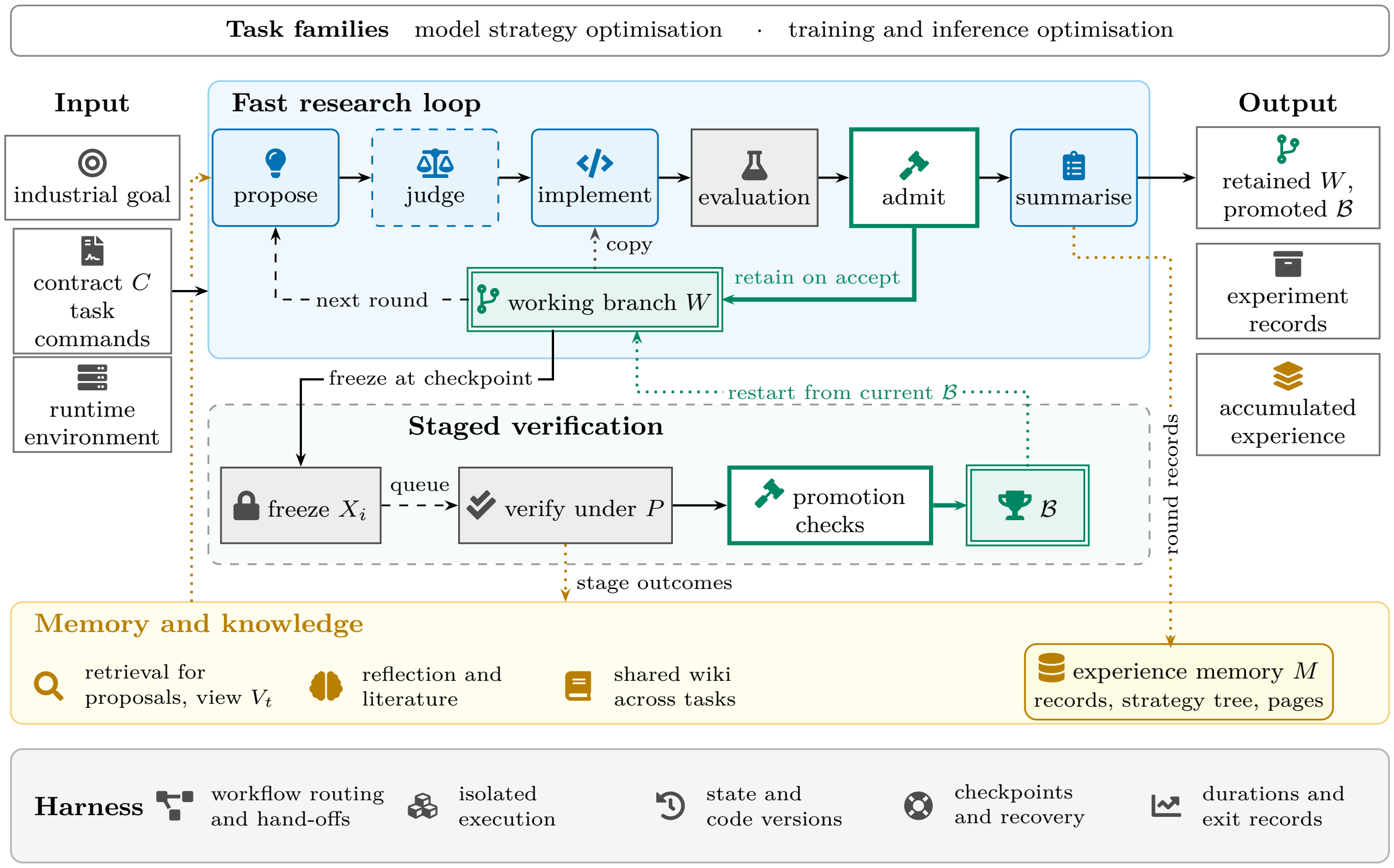}}
\caption{Architecture of \amx{}. The task interface specifies the optimisation goal, contract $C$, executable task commands and runtime environment. Specialised agents generate, rank and implement candidates, while fast admission applies $\mathrm{Decide}_C$ to recorded measurements and retains at most one code version on $W$ per round. Exploration checkpoints produce frozen snapshots $X_i$ for staged verification and promotion to $\mathcal B$ (\Cref{fig:promotion}). Green marks state-updating paths; dotted lines carry information.}
\label{fig:overview}
\end{figure*}

\subsection{Long-Horizon Industrial ML Setting}
\label{sec:setting}

A \emph{candidate} is a proposed modification to the
current model repository, which, once implemented,
yields a code version $x$.
Let $f$ denote the primary metric and $g_j$ a guardrail
metric, with measured values $\hat{f}(x)$ and
$\hat{g}_j(x)$.
Starting from the initial code version $x_0$,
the incumbent after round $t$ is $x_t^\star$
with recorded primary reading $f_t^\star$
(or $f^\star$ when $t$ is implicit).
A \emph{trial} attempts to implement and evaluate
one candidate, with $x_{t,i}$ denoting the resulting
code version when implementation succeeds;
a \emph{round} is a batch of trials starting from
the same incumbent.
Periodically, retained changes on the working branch
$W$ are frozen into a versioned \emph{frozen snapshot}
$X_i$ for staged verification.
\subsection{Task Contracts and Verification Authority}
\label{sec:contract}
\label{def:failures}

A task contract fixes what the search optimises, what it must protect, and how much gain counts.

\begin{definition}[Task contract]
\label{def:contract}
A task contract is a tuple $C = (f, \mathcal{G}, \delta, B)$, where $f$ is the primary metric (written as maximised), $\delta \ge 0$ is the minimum primary gain over the incumbent, and $B$ is the round budget.
Each guardrail $(g_j, \tau_j^-, \tau_j^+, \mathrm{mode}_j) \in \mathcal{G}$ bounds $g_j$ to an interval: in relative mode, $\tau_j^-$ and $\tau_j^+$ are tolerances below and above $\hat{g}_j(x_0)$; in absolute mode, they are absolute limits (either side may be absent).
An engineer writes $C$ before the run; agents may read it, and no stage of the loop rewrites it.
\end{definition}

\paragraph{Verification levels and authority.}
\label{sec:levels}
Level~1 is the fast evaluation that every trial receives within hours, determining whether its trial candidate extends the working branch $W$.
Higher levels $l \ge 2$ verify a frozen snapshot $X_i$ from $W$ under level-specific contracts $C_l$ closer to production, forming the staged verification protocol $P = (C_2, \dots, C_L)$ (Section~\ref{sec:slow}).
Only a frozen snapshot passing $P$ can advance the verified baseline $\mathcal{B}$, following the authority division in Eq.~\eqref{eq:authority}.
\section{AutoModelX System Overview}
\label{sec:overview}

\amx{} automates industrial model optimisation through a long-horizon research loop spanning hypothesis generation, code implementation, experimental evaluation and multi-level admission.
As illustrated in \Cref{fig:overview}, it comprises four components: a unified task interface, a fast research loop paired with asynchronous staged verification, a hierarchical memory and knowledge layer, and a recoverable execution harness.

\subsection{Architecture and unified task interface}
\label{sec:ov-interface}

\amx{} supports two industrial task families: \emph{model strategy optimisation}, which improves predictive and business performance, and \emph{training and inference optimisation}, which improves system efficiency under quality and stability constraints.
Both share a unified task interface specifying an \emph{optimisation goal}, a \emph{task contract} $C$ (\Cref{sec:contract}), executable training and evaluation commands, and a \emph{runtime environment} defining compute resources and dependencies.
The research process maintains the working branch $W$ and the verified baseline $\mathcal B$, while producing traceable experiment records and reusable experience.

\paragraph{Division of authority.}
\label{sec:ov-permissions}
\amx{} separates agent-driven exploration from deterministic state updates. Retention, promotion and recording obey
\begin{equation}
\label{eq:authority}
\begin{gathered}
W\leftarrow x_t \iff d_t=\textsf{accept},\\
\mathcal B\leftarrow X \iff \mathrm{Promote}_P(X),\\
M\leftarrow M\cup\{r\}\ \ \forall r,
\end{gathered}
\end{equation}
where $d_t$ denotes the round-level admission decision and $x_t$ is the code version produced by the contract-passing trial with the best primary-metric reading (\Cref{sec:admission}).
$\mathrm{Promote}_P(X)$ holds only if snapshot $X$ passes protocol $P$ and satisfies the parent-version consistency and release conditions (\Cref{sec:slow}).
Specialised agents guide exploration, but updates to $W$ and $\mathcal B$ are governed exclusively by deterministic rules over recorded measurements and version states.

\subsection{Autonomous research loop}
\label{sec:ov-loop}

At the core of \amx{} is an iterative research loop governed by a deterministic state machine~\cite{anthropic2024effectiveagents,openai2025agentssdk,googleadk2025workflow}, in which specialised agents reason within each stage while programmatic logic controls stage transitions and state updates.

\paragraph{Candidate generation and selection.}
Each round explores improvements to the current incumbent under contract $C$, guided by a compact memory view $V_t$, bottleneck diagnoses and retrieved knowledge.
Proposal agents formulate candidates as falsifiable hypotheses; in judge mode, heterogeneous proposal agents generate candidates independently in parallel, and judges rank them to allocate scarce trial budgets.(\Cref{sec:judge}).

\paragraph{Implementation and fast evaluation.}
Each selected candidate is implemented in an isolated workspace and evaluated using task-defined commands.
Fast evaluation provides trial measurements, typically within hours, while higher-fidelity evaluations are selectively performed on frozen snapshots (\Cref{sec:slow}).

\paragraph{Fast admission.}
Fast admission applies the deterministic contract check $\mathrm{Decide}_C$ to recorded trial measurements.
At most one code version from the contract-passing trials is admitted on working branch $W$ per round; otherwise, $W$ remains unchanged (\Cref{sec:admission}).

\paragraph{Asynchronous staged verification and promotion.}
AutoModelX freezes accumulated changes on working branch \(W\) at exploration checkpoints to produce \textit{frozen snapshots}, each associated with its parent baseline version and verification protocol \(P\). Frozen snapshots undergo asynchronous staged verification, while a new exploration period starts from the current \(\mathcal{B}\) without waiting for verification results. A frozen snapshot is promoted to \(\mathcal{B}\) only after passing staged verification under \(P\) and satisfying the parent-version consistency and release conditions in Eq.~(1); if its parent version becomes stale, its changes are rebased onto the latest \(\mathcal{B}\) and re-verified (\Cref{sec:slow}).

\paragraph{Experience management and reliable execution.}
Trial records and verification verdicts are stored in experience memory $M$ regardless of admission or promotion outcomes.
Accumulated experience is consolidated into a compact proposal agent view $V_t$, with arriving verification verdicts exposed only at exploration checkpoints (\Cref{sec:memory}).
The execution harness supports isolated agent sessions, persistent research state, fault recovery and execution observability, sustaining consistent execution across rounds (\Cref{sec:reliability}).
\section{Core Mechanisms of AutoModelX}
\label{sec:fast}

This section details the four core mechanisms underlying the research loop in Section~\ref{sec:ov-loop}: efficient exploration for hypothesis generation and trial allocation (Section~\ref{sec:judge}), multi-level admission governing working-branch retention and promotion of frozen snapshots (Section~\ref{sec:multilevel}), hierarchical memory for cross-round and cross-task experience reuse (Section~\ref{sec:memory}), and reliable long-horizon execution for fault isolation and recovery (Section~\ref{sec:reliability}).

\begin{figure}[t]
\centering
\includegraphics[width=\columnwidth]{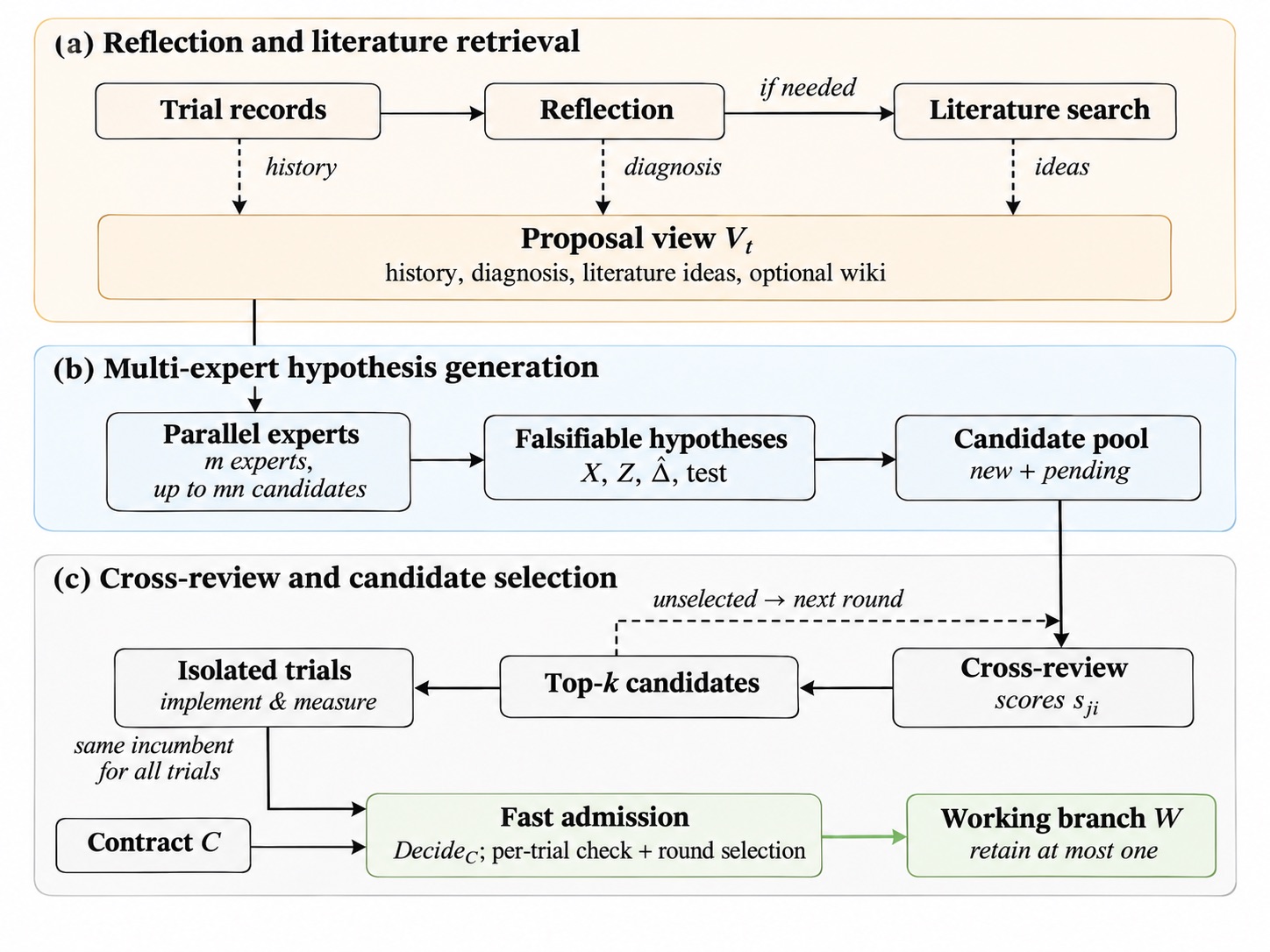}
\caption{Evidence-driven hypothesis generation and candidate selection. (a) Reflection diagnoses bottlenecks and triggers targeted literature retrieval into view $V_t$. (b) Parallel experts formulate falsifiable hypotheses $(X, Z, \hat{\Delta})$ into the candidate pool. (c) Cross-review scores $s_{ji}$ select top-$k$ candidates for isolated trials from the same incumbent (returning unselected candidates to the pool), while fast admission under contract $C$ retains at most one code version on $W$ per round (evaluated in Section~\ref{sec:exp-public}).}
\label{fig:proposals}
\end{figure}

\subsection{Efficient Exploration}
\label{sec:judge}

Generating candidates requires LLM calls, whereas running a trial can consume hours of accelerator time. AutoModelX therefore grounds hypothesis generation in the codebase, accumulated experience, bottleneck diagnoses and external knowledge (Section~\ref{sec:memory}), and selectively allocates trial budgets through an optional \emph{judge mode}.
In judge mode, multiple independent proposal agents (\emph{experts}) generate candidates in parallel, and a panel of judges ranks them through cross-review so that only the top-$k$ selected candidates proceed to separate trials within the same round.
Fast admission applies the deterministic contract check in Eq.~\eqref{eq:decide} to recorded measurements, followed by round-level admission.
Figure~\ref{fig:proposals} summarises this process, from bottleneck diagnosis and knowledge retrieval to multi-expert hypothesis generation, cross-review and candidate selection.

\subsubsection{Bottleneck Diagnosis and Knowledge Retrieval}
\label{sec:proposal-reflection}

As illustrated in Figure~\ref{fig:proposals}(a), reflection diagnoses bottlenecks using accumulated experimental outcomes, refuted research directions and lightweight profiling of the incumbent.
It is triggered before candidate generation after either a configured number of consecutive rejected, or a fixed round interval.

\begin{figure*}[t]
\centering
\resizebox{0.90\textwidth}{!}{\input{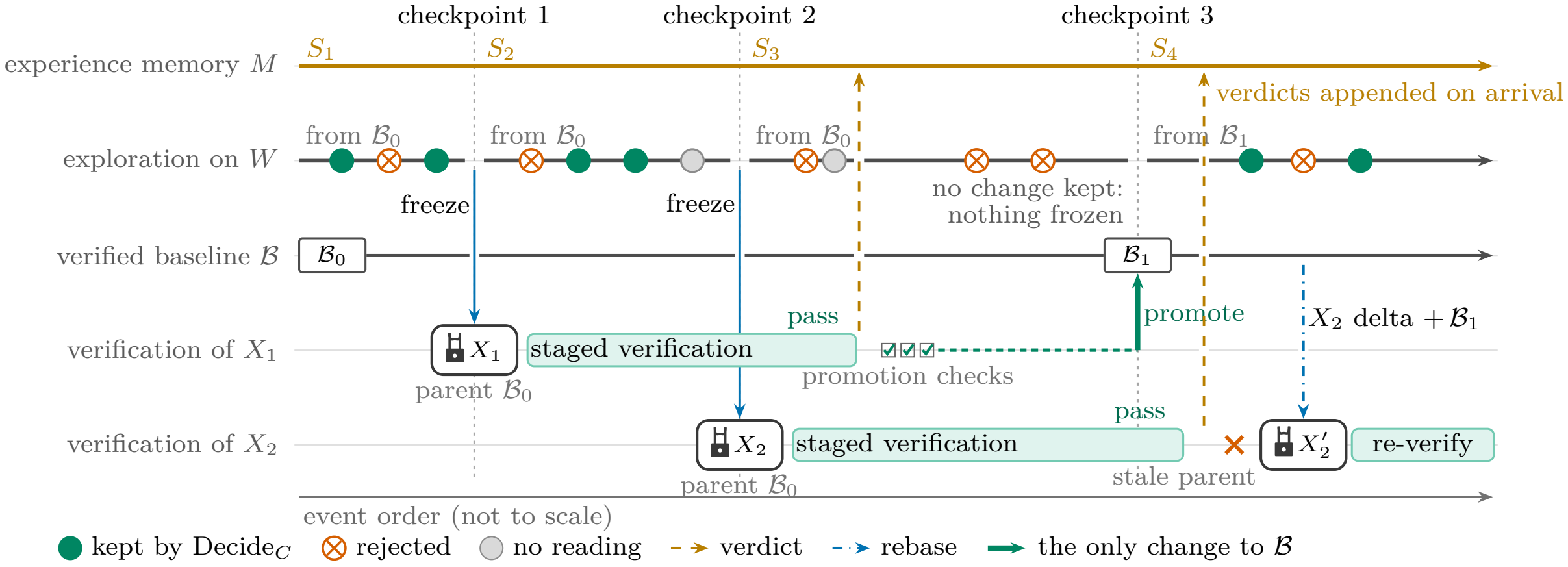}}
\caption{Asynchronous staged verification and promotion (illustrative event sequence). At exploration checkpoint~1, the working branch $W$ is frozen into snapshot $X_1$ with parent $\mathcal{B}_0$, and exploration restarts from $\mathcal{B}_0$ while $X_1$ undergoes verification; $X_2$ is frozen at checkpoint~2 with the same parent. A period with no retained trial candidate freezes nothing. $X_1$ passes verification and all three promotion checks, advancing $\mathcal{B}$ to $\mathcal{B}_1$ at checkpoint~3, after which exploration restarts from $\mathcal{B}_1$. When $X_2$ passes, its parent is stale: its changes are rebased onto $\mathcal{B}_1$ into $X_2'$ and re-verified. Verdicts are appended to memory $M$ on arrival, while the proposal agent's memory snapshot $S_e$ refreshes only at exploration checkpoints.}
\label{fig:promotion}
\end{figure*}

The reflection agent operates on an isolated copy of the incumbent, preserving diagnostic artefacts without modifying the working branch $W$.

Targeted literature retrieval is performed only when reflection produces a diagnostic report, using the identified bottlenecks to guide the retrieval of relevant research ideas, which are stored in experience memory.
Reflection's diagnostic report and retrieved ideas inform subsequent candidate generation through $V_t$ (Section~\ref{sec:memory}, evaluated in \Cref{sec:exp-memory,sec:exp-reflection}).

\subsubsection{Multi-Expert Hypothesis Generation}
\label{sec:proposal-hypotheses}

As shown in Figure~\ref{fig:proposals}(b), proposal agents formulate candidates as explicit, falsifiable hypotheses specifying the target problem and supporting evidence, a prediction that change $X$ improves metric $f$ by approximately $\hat{\Delta}$ through mechanism $Z$, and the intended code modification.
After each trial, an analysis agent assesses whether the measurements and artefacts support or contradict the hypothesis, or are insufficient to draw a conclusion; this assessment is incorporated into experience memory through the round summary (Section~\ref{sec:memory}).

\paragraph{Parallel expert proposals.}
In judge mode, $m$ experts independently generate $n$ distinct candidates each in parallel, yielding up to $mn$ new candidates per round without access to one another's outputs.
The evaluated configurations use heterogeneous LLMs to diversify exploration.

\subsubsection{Cross-Review and Candidate Selection}
\label{sec:proposal-allocation}

As shown in Figure~\ref{fig:proposals}(c), cross-review guides the allocation of limited trial budgets, while fast admission under contract $C$ governs retention.

Each judge first assesses the current experimental state from prior-round experience, including supported and unsupported directions and the current bottleneck, then classifies each candidate as extending a supported direction, repeating an unsupported direction, or introducing a new direction. It then scores each candidate by priority: consistency with prior evidence, hypothesis--codebase alignment, and implementation risk. A candidate's fused score is the mean of all available judge scores, and the top-$k$ candidates are selected for experimental evaluation. Each selected candidate enters a separate trial (code implementation plus experimental evaluation), and all trials in a round start from the same incumbent. Candidates outside the top-$k$ are not eliminated immediately; they enter a proposal pool of size $S$ and are re-evaluated alongside new candidates in later rounds, retaining the chance to be tested and thus preserving proposal diversity and stochasticity.
\subsection{Multi-Level Admission}
\label{sec:multilevel}

AutoModelX assigns distinct update authorities by verification level.
\emph{Fast admission} determines which evaluated trial candidates can be admitted to the working branch $W$ under task contract $C$ (Section~\ref{sec:admission}), whereas \emph{asynchronous staged verification and promotion} determine which frozen snapshots advance the verified baseline $\mathcal{B}$ under protocol $P$ (Section~\ref{sec:slow}).
Both layers operate deterministically over recorded readings, fixed contracts, and version states.

\subsubsection{Fast Admission on the Working Branch}
\label{sec:admission}

Fast admission uses recorded fast-evaluation readings and the engineer-written contract $C$ (Definition~\ref{def:contract}) in two deterministic steps: a per-trial contract check and round-level working-branch admission.

\paragraph{Contract check.}
Each selected candidate is implemented and evaluated in an isolated trial, then checked against $C$.

\begin{definition}[Admission rule]
\label{def:admission}
Let $x_0$ denote the unmodified starting model evaluated in Round~0, with reference guardrail readings $b_j = \hat{g}_j(x_0)$, and let $x_{t-1}^\star$ denote the incumbent before round $t$ with recorded primary reading $f_{t-1}^\star$.
For the $i$-th trial candidate $x_{t,i}$ in round $t \ge 1$, the contract check evaluates in order:
\begin{equation}
\label{eq:decide}
\small
a_{t,i} = \mathrm{Decide}_C(x_{t,i}) =
\begin{cases}
\mathrm{none},   & \text{no valid reading of } f,\\
\mathrm{reject}, & \exists\, j \in \mathcal{G}_{\mathrm{chk}}(x_{t,i}) : \mathrm{viol}_j(x_{t,i}),\\
\mathrm{accept}, & \hat{f}(x_{t,i}) - f_{t-1}^\star \ge \delta,\\
\mathrm{reject}, & \text{otherwise,}
\end{cases}
\end{equation}
and $x_{t,i}$ passes admission if and only if $a_{t,i} = \mathrm{accept}$.
\end{definition}

Guardrail bounds are $[l_j,u_j]=[b_j-\tau_j^-,b_j+\tau_j^+]$ for relative guardrails and $[\tau_j^-,\tau_j^+]$ for absolute guardrails, with unspecified sides unbounded.
The checked set $\mathcal{G}_{\mathrm{chk}}(x)$ contains absolute guardrails and relative guardrails with available readings and references; $\mathrm{viol}_j(x)$ holds when $\hat{g}_j(x)\notin[l_j,u_j]$.
All trial candidates in a round use the same $f_{t-1}^\star$ and $b_j$, with optional re-measurement near $\delta$.

\paragraph{Working-branch admission.}
After all trial candidates in round $t$ are checked, the admitted candidate with the highest primary reading extends $W$ as $x_t$ ($d_t=\mathrm{accept}$); if none passes, $W$ remains at $x_{t-1}^\star$ ($d_t=\mathrm{reject}$).
Admitted but unretained candidates return to the proposal pool, and program-computed outcomes are persisted to experience memory before $W$ is updated.

\subsubsection{Asynchronous Staged Verification and Promotion}
\label{sec:slow}

Fast evaluation provides frequent feedback, but its proxy measurements may not reflect production impact; waiting for higher-confidence checks after every trial would stall exploration.
AutoModelX therefore freezes accumulated gains on working branch $W$ into immutable snapshots at exploration checkpoints and verifies them asynchronously under protocol $P$, while restarting exploration from the current verified baseline $\mathcal{B}$ (Figure~\ref{fig:promotion}).

\paragraph{Exploration checkpoints and snapshot freezing.}
\label{sec:slow-checkpoint}
A checkpoint triggers when cumulative fast-evaluation gain on $W$ over its parent baseline reaches $\theta_{\mathrm{ck}}$ or after $K$ rounds, whichever comes first.
If no candidate was retained, $W=\mathcal{B}$ and nothing is frozen.
Otherwise, accumulated changes on $W$ become a versioned \emph{frozen snapshot} $X_i$ recording its code version, cumulative diff, fast readings, proposals, parent baseline, and protocol $P$.
$X_i$ enters the asynchronous queue while $W$ restarts from the current $\mathcal{B}$.

\paragraph{Staged verification.}
\label{sec:slow-stages}
Following multi-fidelity screening principles~\cite{jamieson2016successivehalving,li2018hyperband}, protocol $P=(C_2,\dots,C_L)$ chains progressively stronger stages, such as full-data offline evaluation, traffic simulation, and online controlled experiments~\cite{kohavi2020trustworthy}; each stage uses a contract of the form in Definition~\ref{def:contract}.
A stage ends in \texttt{pass}, \texttt{observe}, or \texttt{stop}; \texttt{observe} triggers additional measurement and becomes \texttt{unresolved} if still indecisive.

\paragraph{Version-consistent promotion and rebase.}
A frozen snapshot $X_i$ advances $\mathcal{B}$ at the end of the current period only if it passes all required stages of $P$, its parent matches the current $\mathcal{B}$, and it satisfies the release conditions of $P$.
If another snapshot is promoted while $X_i$ is pending, its changes are rebased onto the current $\mathcal{B}$ into $X_i'$ and re-verified under $P$ (at most once), since a clean merge does not guarantee preserved gains.
All verdicts are appended to memory $M$ on arrival and exposed at the next exploration checkpoint through $S_e$ (Section~\ref{sec:memory-across}).

\subsection{Hierarchical Memory and Knowledge Management}
\label{sec:memory}

\begin{figure}[t]
\centering
\begingroup%
\newcommand{\memsub}[1]{\mbox{\fontsize{7.2}{8}\selectfont\itshape #1}}%
\begin{tikzpicture}[
  fig, x=1mm, y=-1mm,
  font=\fontsize{8}{9}\selectfont,
  memlabel/.style={font=\fontsize{8}{9}\selectfont\bfseries,
    anchor=west, inner sep=0pt},
  membox/.style={inputbox, rounded corners=1.5pt,
    inner xsep=1mm, inner ysep=1mm, outer sep=0pt,
    font=\fontsize{8}{9}\selectfont},
  memnote/.style={font=\fontsize{8}{9}\selectfont,
    inner sep=0.5mm, align=center},
  memwrite/.style={flow, draw=storeC},
  memread/.style={back, draw=storeC, line width=0.75pt},
  meminfo/.style={info, draw=agentC}
]
\path[codelane] (0,0) rectangle (82,18);
\node[memlabel] at (3,3.5) {(a) Within a round};
\node[membox, minimum width=15mm, minimum height=5.5mm] (proposal) at (10,9.5) {Proposal};
\node[membox, minimum width=18mm, minimum height=5.5mm] (code) at (29.5,9.5) {Code + diff};
\node[membox, minimum width=21mm, minimum height=5.5mm] (logs) at (52,9.5) {Readings + logs};
\node[membox, minimum width=14mm, minimum height=5.5mm] (analysis) at (72.5,9.5) {Analysis};
\draw[flow, draw=codeC] (proposal.east) -- (code.west);
\draw[flow, draw=codeC] (code.east) -- (logs.west);
\draw[flow, draw=codeC] (logs.east) -- (analysis.west);
\node[memnote] at (41,15) {Structured state + file artefacts};

\path[storelane] (0,20) rectangle (82,79);
\node[memlabel] at (3,23.5) {(b) Across rounds};
\node[membox, minimum width=32mm, minimum height=7mm] (fast) at (23,30) {Fast records};
\node[membox, minimum width=33mm, minimum height=7mm] (staged) at (60,30)
  {Staged results\\$(X_{\memsub{i}},\,\mathrm{stage})$};
\draw[storebox, rounded corners=2.5pt] (5,40) rectangle (77,60.5);
\node[font=\fontsize{8}{9}\selectfont\bfseries] at (41,43.5) {Experience memory $M$};
\node at (23,48.5) {Directions $T_{\memsub{t}}$};
\node at (59,48.5) {Knowledge pages $K_{\memsub{t}}$};
\node at (41,53.5) {Reflection $D$, ideas $I_{\memsub{t}}$, pool};
\draw[draw=storeC, line width=0.45pt] (5,56) -- (77,56);
\node[memnote] at (41,58.2) {Staged result records};
\draw[memwrite] (fast.south) -- (23,40);
\draw[memwrite] (staged.south) -- (60,40);
\node[memnote, anchor=west] at (24,36.8) {each round};
\node[memnote, anchor=east] at (59,36.8) {on arrival};

\node[membox, draw=storeC, fill=white, minimum width=32mm,
  minimum height=6mm] (snapshot) at (23,67) {Snapshot $S_{\memsub{e}}$};
\node[membox, draw=storeC, fill=white, minimum width=28mm,
  minimum height=6mm] (view) at (60,67) {View $V_{\memsub{t}}$};
\draw[memread] (23,60.5) -- (snapshot.north);
\node[memnote, anchor=west] at (24,62.2) {checkpoint};
\draw[memread] (snapshot.east) -- (view.west);
\draw[memread] (77,53.5) -- (79.5,53.5) -- (79.5,67) -- (view.east);
\node[memnote] at (65,62.2) {each round};
\node[agentbox, font=\fontsize{8}{9}\selectfont, inner sep=1mm,
  minimum width=28mm, minimum height=5mm, outer sep=0pt] (next) at (60,75.5) {Next proposal};
\draw[meminfo] (view.south) -- (next.north);

\path[codelane] (0,81) rectangle (82,104.5);
\node[memlabel] at (3,84.5) {(c) Across tasks};
\node[membox, minimum width=34mm, minimum height=5.5mm] (wiki) at (22,90) {Shared Wiki};
\node[membox, minimum width=34mm, minimum height=5.5mm] (literature) at (61,90) {External lit.};
\node[agentbox, font=\fontsize{8}{9}\selectfont, inner sep=1mm,
  minimum width=36mm, minimum height=5.5mm, outer sep=0pt] (roles) at (22,100.5) {Proposer / Reflection};
\node[membox, draw=storeC, minimum width=34mm,
  minimum height=5.5mm] (ideas) at (61,100.5) {Ideas $I_{\memsub{t}}$ in $M$};
\draw[meminfo] (wiki.south) -- (roles.north);
\node[memnote, anchor=west] at (23,95.2) {optional};
\draw[memwrite] (literature.south) -- (ideas.north);
\node[memnote, anchor=west] at (62,95.2) {top-5 in $V_{\memsub{t}}$};
\end{tikzpicture}%
\endgroup%
\caption{Hierarchical memory architecture. (a)~Within-round memory preserves structured state and raw logs before clearing transients upon decision persistence. (b)~Cross-round memory consolidates outcomes into strategy tree $T_t$ and knowledge pages $K_t$ exposed via compact view $V_t$, while arriving staged-verification verdicts refresh at exploration checkpoints through snapshot $S_e$. (c)~Cross-task memory adds optional shared Wiki and literature retrieval. Memory guides exploration without entering $\mathrm{Decide}_C$.}
\label{fig:memory}
\end{figure}
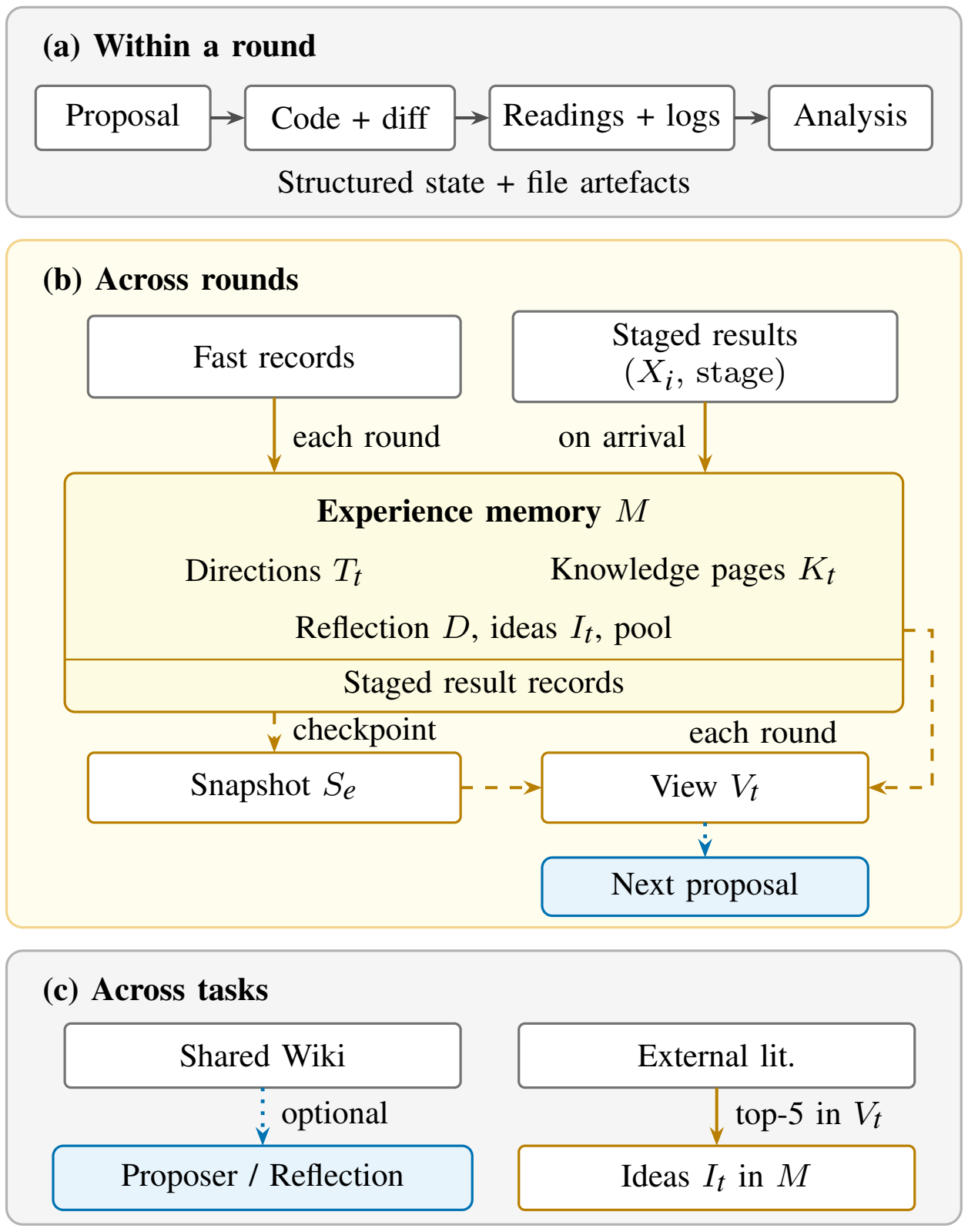

Over dozens or hundreds of rounds, accumulated proposals, code diffs, training logs and analyses quickly exceed an agent's context capacity and obscure useful evidence.
AutoModelX therefore separates detailed audit records from the context exposed to proposal agents through \emph{experience consolidation}---converting raw experimental records into reusable insights that guide subsequent proposals and reflection (Section~\ref{sec:proposal-reflection}).
To balance fidelity, context efficiency and reuse, AutoModelX organises memory into three layers (Figure~\ref{fig:memory}): within-round memory for stage-level execution, cross-round memory for consolidated experience via progressive disclosure, and cross-task memory for shared knowledge reuse.

\subsubsection{Within-Round Information Preservation}
\label{sec:memory-within}

As illustrated in Figure~\ref{fig:memory}(a), within-round memory combines structured state---preserving proposals, hypotheses, execution outputs, measurements including repeated runs, and analyses---with persistent file artefacts storing detailed logs.
Once a round's admission decision is persisted, transient within-round state is cleared while concise summaries are consolidated into historical experience and raw artefacts remain retrievable on demand.

\subsubsection{Cross-Round Experience Consolidation}
\label{sec:memory-across}

As illustrated in Figure~\ref{fig:memory}(b), experience memory $M$ comprises six components.
The \emph{experiment history} serves as an audit log of decisions and readings for deterministic replay.
The \emph{strategy tree} $T_t$ organises historical rounds and trials hierarchically by exploration direction, recording each entry's outcome status, change, measured effect, insight and suggested next step; statuses (\texttt{accept}, \texttt{reject}, \texttt{none}, \texttt{not implemented} and \texttt{measured} for contract-passing but unretained trial candidates in judge mode) are fixed by recorded admission and execution outcomes rather than agent judgement.
\emph{Knowledge pages} consolidate cross-round insights and cumulative effects per strategy family, complemented by the latest reflection report, literature-derived ideas and the proposal pool (Section~\ref{sec:judge}).

\paragraph{Strategy tree as an experience hierarchy.}
Prior evolutionary and tree-search agents index evaluated programs or solution directions in archives~\cite{novikov2025alphaevolve,lange2025shinkaevolve,jiang2025aide,toledo2025aira,jin2026arbor}; AutoModelX instead evolves the retained codebase along a single code lineage within each fast exploration period, with every trial starting from the current incumbent.
Exploration experience from successful and refuted directions is indexed in $T_t$ to guide future proposals.

\paragraph{Progressive disclosure and role-scoped context.}
AutoModelX constructs a compact proposal agent view $V_t$ containing the strategy tree, references to knowledge pages, the latest reflection report and artefact paths, the five highest-ranked literature-derived ideas, the proposal pool and the incumbent code.
Through two-level \emph{progressive disclosure}~\cite{anthropic2025skills}, initial context grows with strategy entries rather than raw logs, while detailed knowledge pages open on demand.
Context is also role-scoped~\cite{beurerkellner2025designpatterns,anthropic2025contextengineering}: proposal agents consume consolidated experience, whereas reflection agents inspect raw artefacts and logs, with each fresh agent session reconstructing context from persisted state rather than conversation history~\cite{anthropic2026harnessdesign}.

\paragraph{Evidence precedence.}
 Measurement-based diagnoses from the latest reflection report take priority over consolidated historical experience in the strategy tree, which in turn takes priority over untested literature-derived ideas.

\paragraph{Consistency of asynchronous feedback.}
\label{sec:memory-checkpoint}
Under staged verification (Section~\ref{sec:slow}), verdicts for frozen snapshots may arrive hours or days later.
Each arriving verdict is immediately appended to $M$ with its snapshot and stage identity regardless of promotion outcome, but exposed to proposal agents through a consistent memory snapshot $S_e$ refreshed only at exploration checkpoints.
All rounds within an exploration period thus observe identical staged evidence while fast readings update $V_t$ after every round, keeping fast and staged records distinct.

\subsubsection{Cross-Task Knowledge Reuse}
\label{sec:memory-cross-task}

As illustrated in Figure~\ref{fig:memory}(c), AutoModelX expands exploration beyond single-task history via an optional local LLM Wiki and targeted literature retrieval.
When enabled, proposal agents and reflection agents may retrieve team-level project knowledge from the Wiki, recording only actually accessed pages when reference tracking is active; execution degrades gracefully if the Wiki is unavailable.
Literature-derived ideas from reflection (Section~\ref{sec:proposal-reflection}) are likewise stored in $M$ and surfaced through $V_t$, with all resulting candidates subject to task-specific experimentation and deterministic admission.

\subsection{Reliable Long-Horizon Execution}
\label{sec:reliability}

Industrial research processes spanning dozens or hundreds of rounds must maintain execution continuity and state consistency despite growing research context, asynchronous compute jobs and infrastructure faults.
Relying on a single LLM agent to orchestrate the entire research process may lead to context interference, error propagation and unintended deviations from the prescribed workflow.
AutoModelX therefore separates autonomous reasoning from deterministic process control: a program-controlled state machine governs execution, specialized agents perform stage-level reasoning in isolated sessions, and persistent state enables reliable recovery across rounds.

\begin{figure}[!b]
\centering
\includegraphics[width=0.92\columnwidth]{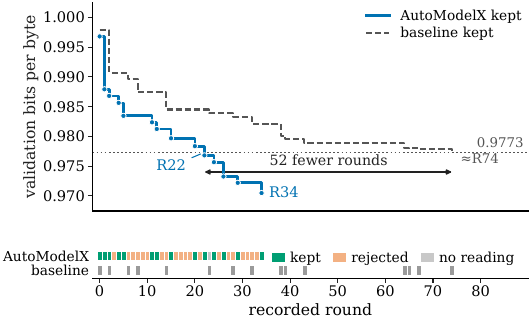}
\caption{\amx{} reaches lower validation bits per byte in fewer rounds than the baseline loop~\cite{karpathy2026autoresearch} (one run each; reflection-on run of RQ4). \amx{} first passes the baseline best (0.9773, approximately R74) at R22 and reaches 0.9705 at R34. Bottom strips show per-round outcomes.}
\label{fig:loops}
\end{figure}
\begin{figure*}[!t]
\centering

\includegraphics[width=0.90\textwidth]{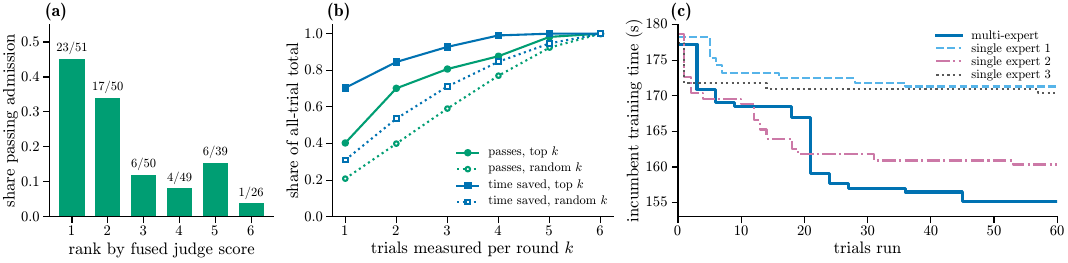}
\caption{Judge ranking and parallel experts, one run each. \textbf{(a)}~Share of trials at each rank of the fused judge score that passed admission, with counts. \textbf{(b)}~Replay holding the logged incumbents fixed: passes and best-trial time saved when only the top $k$ trials of a round are measured, against random draws of the same size, as shares of the all-trial totals (57 passes, 54,791 ms). \textbf{(c)}~Incumbent training time over trials run, including trials without a reading, for the multi-expert run (three trials per round) and three single-expert runs (one per round); by 21 trials the multi-expert run is below every single-expert final value.}
\label{fig:public}

\vspace{0.5em}

\includegraphics[width=0.90\textwidth]{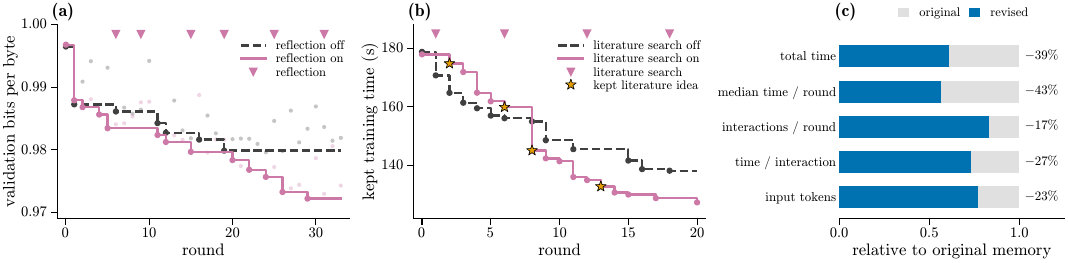}
\caption{Experience improves progress and proposal efficiency, one run per arm. \textbf{(a)}~Reflection on and off on the fixed-time LM task, Rounds 0--33: validation bits per byte; dots are rejected trials, lines the kept model, and triangles the rounds with a reflection. One rejected reading (1.024, Round~4) is off-scale. \textbf{(b)}~Literature search on and off on the public training-time task, Rounds 0--20: kept training time; triangles mark rounds with a search and stars kept models traced to a paper. \textbf{(c)}~Five proposal-stage measures over Rounds 1--36; revised memory relative to the original (grey), with the percentage change.}
\label{fig:experience}

\end{figure*}

\subsubsection{State-Machine-Orchestrated Execution}
\label{sec:orchestration}

AutoModelX orchestrates each round through a deterministic state machine, covering intake, candidate generation, implementation, fast evaluation and fast admission.
The framework invokes reflection according to predefined trigger conditions (Section~\ref{sec:proposal-reflection}), enables judge mode when configured, dispatches training and evaluation commands to local or remote computing resources, and handles failed or timed-out agent calls through retries and fallback models.
Agents reason within assigned stages and cannot override stage transitions or termination rules.

\paragraph{Independent agents and context isolation.}
AutoModelX assigns specialised agents to candidate generation, candidate selection, implementation and experimental analysis.
Each agent invocation starts a fresh session and reconstructs the required context from structured research state rather than conversation history, reducing cross-stage interference and enabling independent retries of individual stages.

\paragraph{Persistent research state.}
Persistent research state, including the current round, candidates, code versions, measurements, execution status and experience memory, is decoupled from transient agent context.
Each stage reads its inputs from this state and writes structured outputs back to it, keeping transient within-round state separate from consolidated cross-round memory (Section~\ref{sec:memory}).

\subsubsection{Execution Harness and Recovery}
\label{sec:harness}

Building on the state machine, an execution harness enforces version consistency, fault isolation, recovery and observability.

\begin{itemize}
    \item \emph{Code version management.} Each candidate is implemented in an isolated Git workspace branched from the incumbent; for multi-repository tasks, a workspace version tracks commits across all participating repositories as an atomic unit. Only the code version selected through round-level retention updates the working branch $W$ within each round (Section~\ref{sec:admission}), while available code diffs from rejected or failed trials remain archived for auditing and rollback.
    \item \emph{Sandboxed execution.} Trials run in isolated environments with read-only access to the implemented code, writing execution outputs to a separate artefact layer to isolate trial failures and protect the incumbent. In judge mode, implementation attempts that produce no code changes are retried with feedback. If no changes are produced after retries, the outcome is recorded without consuming training resources.
    \item \emph{Recovery checkpoints.} After each decision, the execution harness atomically saves research state, code versions and research history as a \emph{recovery checkpoint}. Upon interruption, execution resumes from the latest valid recovery checkpoint and reruns only the interrupted round; newly generated candidates may differ due to the non-deterministic nature of agent reasoning. Recovery checkpoints support fault recovery and are distinct from exploration checkpoints (Section~\ref{sec:slow-checkpoint}), which capture accumulated changes on $W$ as frozen snapshots for staged verification.
    \item \emph{Execution observability.} The execution harness logs stage status, experimental metrics, LLMs used for agent calls, trial durations, local accelerator utilisation and termination reasons for unmeasured trials. These records distinguish infrastructure and code faults from measured rejections, supporting diagnosis and reflection.
\end{itemize}
\setcounter{dbltopnumber}{2}

\section{Experiments}
\label{sec:eval}
\label{sec:experiments}

We evaluate how the mechanisms of \amx{} contribute to effective, constrained, and sustained search through five research questions.
On public tasks, \textbf{RQ1} compares end-to-end search efficiency with the public AutoResearch baseline~\cite{karpathy2026autoresearch}, \textbf{RQ2} tests judge ranking, \textbf{RQ3} tests parallel multi-expert proposal, and \textbf{RQ4} isolates reflection, literature search, and hierarchical memory.
On industrial records, \textbf{RQ5} traces asynchronous staged verification and version-consistent promotion.
Three industrial cases then connect these mechanisms to deployment and a 150-round search.

\subsection{Setup}
\label{sec:exp-protocol}

\begin{figure*}[t]
\centering
\includegraphics[width=\textwidth]{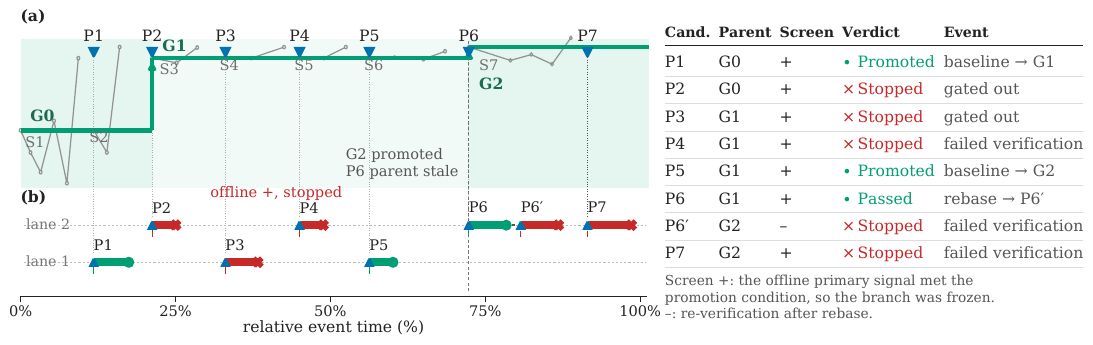}
\caption{De-identified staged-verification trace from an industrial search.
\textbf{(a)} Grey trajectories represent fast-evaluation segments, while the green staircase tracks verified baseline updates (G0 $\rightarrow$ G1 $\rightarrow$ G2), with triangles marking snapshot freezes.
\textbf{(b)} Asynchronous verification windows distinguish promoted, rejected, and rebased snapshots.
P6 passes verification but requires rebase onto G2 due to its stale parent version.
Both the rebased snapshot P6$'$ and the independently generated P7 fail verification.
Raw values and identifiers are withheld.}
\label{fig:admission-trace}
\end{figure*}

\paragraph{Public tasks.}
We evaluate \amx{} on two public language-model
optimisation tasks with complementary objectives.
\textit{Fixed-time language modelling.}
Following the public AutoResearch baseline~\cite{karpathy2026autoresearch},
this task minimises validation bits per byte under
a fixed training-time budget.
It is used for the end-to-end baseline comparison
(RQ1) and the reflection study (RQ4).
\textit{Training-time optimisation.}
Following the nanoGPT speedrun setting, this task
minimises the training time of a small GPT-style
language model while constraining its final
validation loss.
It is used to evaluate judge ranking (RQ2),
multi-expert exploration (RQ3), and literature
retrieval (RQ4).

\paragraph{Industrial tasks.} We use \amx{} on two task families: model-strategy optimisation for a candidate-generation task and a conversion-value task, and training-and-inference optimisation for an industrial training framework.
Proprietary business metrics and vertical identifiers are anonymised; reported changes are relative to the corresponding recorded baseline.

\subsection{Components on public tasks}
\label{sec:exp-public}
Public trials run in minutes, enabling exhaustive ranking measurements and matched-round or matched-trial comparisons.

\subsubsection{RQ1: Does AutoModelX improve over the public baseline?}
\label{sec:exp-baseline}
\amx{} reaches a better model in fewer recorded search rounds than the public baseline~\cite{karpathy2026autoresearch}.
From close starting points, \amx{} reached 0.9705 validation bits per byte at Round~34 against the baseline's 0.9773 at Round~74, first passing that endpoint at Round~22 (\Cref{fig:loops}).

\subsubsection{RQ2: Does judge ranking predict measured outcomes?}
\label{sec:exp-judge-rank}
Across all 265 ranked trials in 51 rounds, 23 of 51 top-ranked trials passed admission, against 17 of 50 second-ranked and 17 of 164 lower-ranked trials; the fused score separated passing from rejected trials with an AUC of 0.787 (\Cref{fig:public}a).
In a replay holding logged incumbents fixed, the top two ranks occupied 101 of 265 trial slots but contained 40 of the 57 passes and 84.6\% of the per-round best time saved across all measured trials, against 22.8 passes expected for two random trials (\Cref{fig:public}b).
Each judge favoured its own model's proposals by $+0.19$ to $+1.19$ points on a 0--10 scale; removing those scores retained an AUC of 0.782.
Cross-model scoring therefore retains useful selection signal after own-model preference is removed.

\subsubsection{RQ3: Are multiple experts more effective than a single expert?}
\label{sec:exp-experts}
Parallel experts reach a better incumbent with fewer trials than the single-expert alternatives.
With six candidates and three measured trials per round, the multi-expert run lowered training time by 13.0\% over 60 trials; after 21 trials, its incumbent training time was already below the final value of every single-expert run (\Cref{fig:public}c).
Those runs ended 3.6\%, 10.0\%, and 3.7\% below their Round-0 readings.
The matched comparison supports parallel proposal generation paired with top-$k$ trial allocation.

\subsubsection{RQ4: Does cross-round experience aid long-horizon search?}
\label{sec:exp-experience}
Experience consolidation improves progress and proposal efficiency through three complementary mechanisms.
We compare reflection on and off at matched rounds, literature search on and off along the same task, and two memory versions over the same proposal stages (\Cref{fig:experience}).

\paragraph{Reflection sustains progress through stalls.}\label{sec:exp-reflection}
Over matched Rounds~0--33, reflection doubled kept improvements and shortened the longest stall from 14 rounds to 5 (\Cref{fig:experience}a).
The reflection-on run triggered at Rounds~6, 9, 15, 19, 25, and~31; within five rounds of each of the first five triggers, it admitted a better model and reached 0.9722 at Round~29.
The reflection-off run hit a bottleneck after Round~19 and could no longer explore better proposals.

\begin{figure*}[t]
\centering
\includegraphics[width=0.96\textwidth]{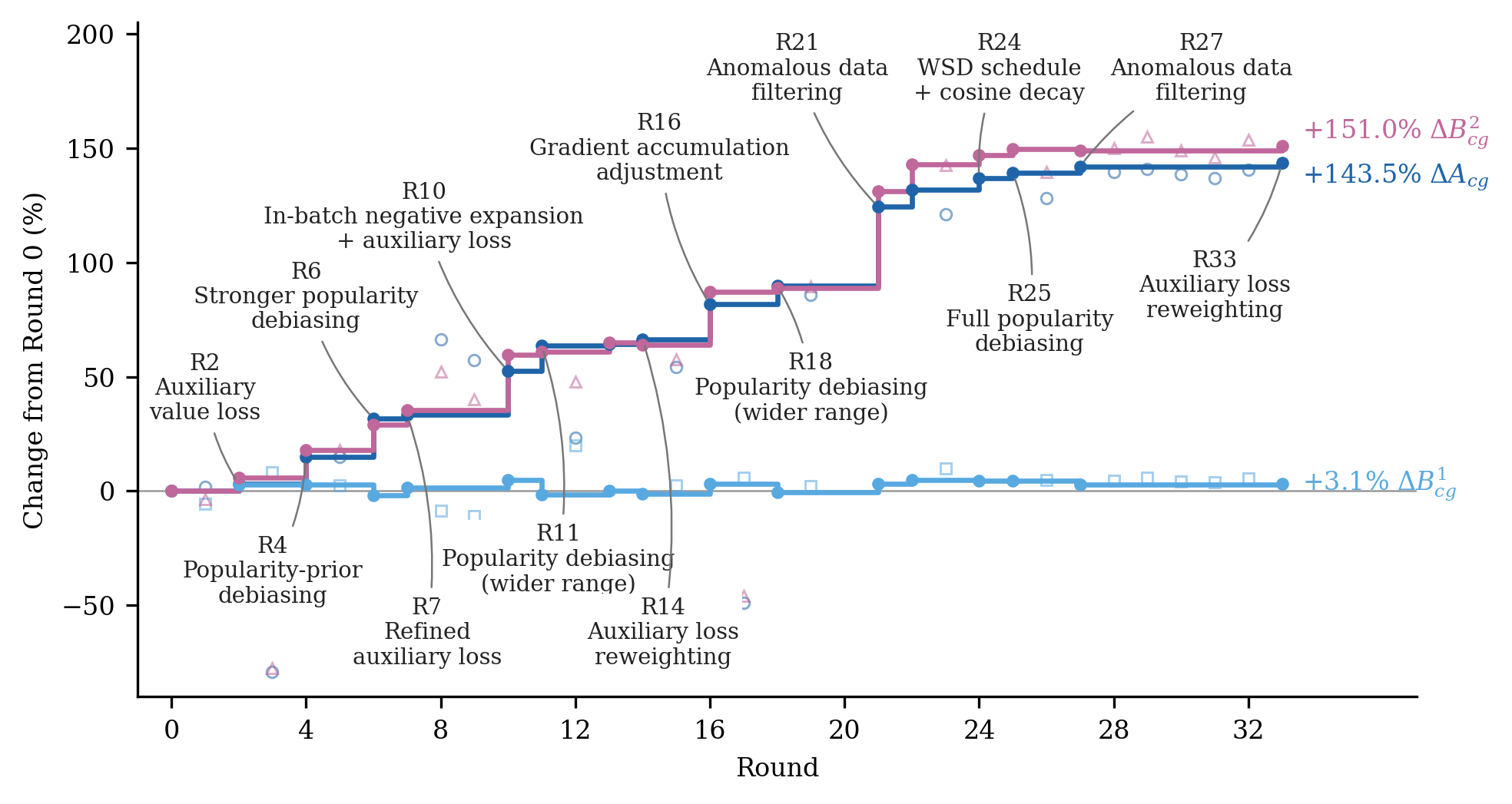}
\caption{33-round industrial candidate-generation search
(16 admitted rounds, 48.5\% acceptance rate).
Trajectories track incumbent relative gains in the
primary metric $A_{\mathrm{cg}}$ (+143.5\%) and
two guardrail metrics $B_{\mathrm{cg}}^1$ (+3.1\%)
and $B_{\mathrm{cg}}^2$ (+151.0\%) from Round~0,
with callouts marking representative retained
optimisations.}
\label{fig:cg_traj}
\end{figure*}

\paragraph{Literature search accelerates early progress.}
On the public training-time task, the run with literature search reached 127,489 ms at Round~20, a level the run without it first passed at Round~34 (\Cref{fig:experience}b).
Four kept models trace to paper-derived ideas at Rounds~2, 6, 8, and~13; the search-enabled run then led from Round~8 through Round~20, when the other run retained 138,275 ms.
The estimated contribution of literature-linked steps is 43.6\%.

\paragraph{Hierarchical memory lowers proposal cost.}\label{sec:exp-memory}
Compared with the original flat-history memory over Rounds~1--36, the three-layer organisation cut total proposal-stage time by 39\%, median round proposal time by 43\% (\Cref{fig:experience}c), tool interactions by 17\%, per-interaction length by 27\%, and proposer input tokens by 23\%.
The result shows why memory organisation matters as long-horizon records grow.

\subsection{Staged verification on industrial tasks}
\label{sec:exp-long}

We evaluate how asynchronous staged verification and version-consistent baseline promotion operate on industrial tasks.

\subsubsection{RQ5: How does staged verification connect exploration to baseline promotion?}
\label{sec:exp-slow}
\Cref{fig:admission-trace} presents a de-identified execution trace of two-level admission in an industrial search, illustrating how exploration proceeds without waiting for staged verification.
In Panel~(a), grey trajectories represent fast-evaluation segments, while the green staircase tracks updates to the verified baseline $\mathcal{B}$.
When a working-branch segment meets the checkpoint condition, its accumulated changes are frozen into a snapshot for staged verification, and exploration restarts from the current verified baseline.
Snapshots P1 and P5 pass staged verification and are promoted at subsequent exploration checkpoints, establishing baselines G1 and G2, respectively.
In contrast, P2, P3, and P4 are rejected despite favourable fast-evaluation results.

Panel~(b) illustrates asynchronous verification and the importance of parent-version consistency.
At the checkpoint following S6, P6 is frozen from G1 while P5 is promoted to G2, rendering P6's parent version stale.
Although P6 passes staged verification, its changes must be rebased onto G2 to form P6$'$ and undergo re-verification.
The rebased snapshot fails verification, as does P7, an independent snapshot generated from exploration on G2.
Consequently, neither snapshot advances the verified baseline.

This trace illustrates that favourable fast-evaluation results do not guarantee promotion, and that improvements verified against an earlier baseline may no longer hold when combined with a newer one, motivating version-consistent promotion and mandatory re-verification.

\begin{figure*}[t]
    \centering
    \includegraphics[width=0.96\textwidth]{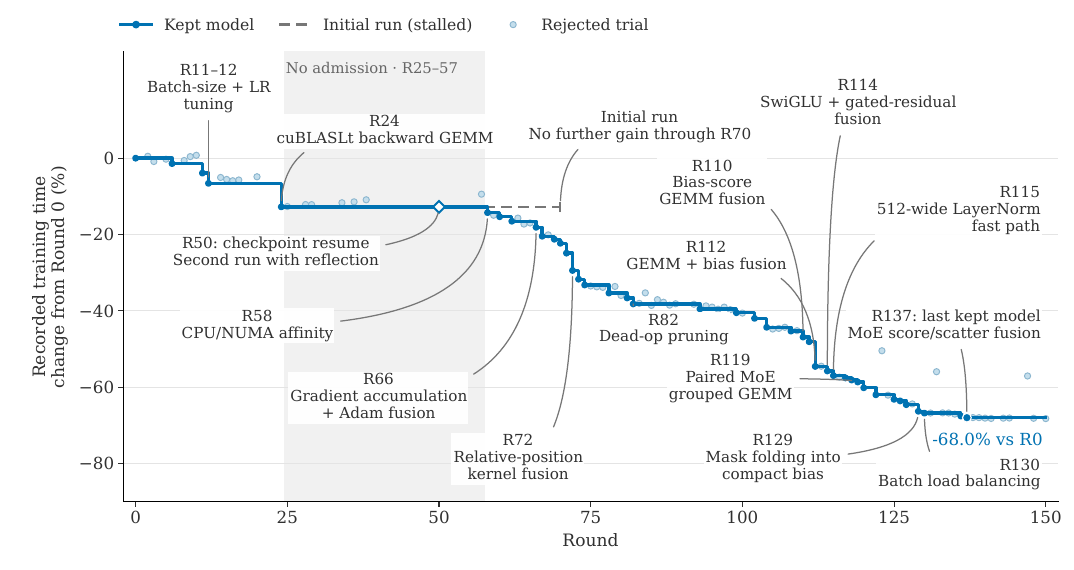}
    \caption{150-round industrial training-time optimisation (``Task TT'', $-68.0\%$ at R137, $3.13\times$ throughput). Blue curve tracks the best kept model; grey band (R25--57) marks the 33-round stall. Resuming from the R50 checkpoint with diagnostic reflection enabled unlocked CPU/NUMA affinity at R58 and two subsequent fusion/GEMM waves, whereas the unreflected initial run plateaued through R70. Callouts highlight representative cross-layer changes across scheduling, graph pruning/fusion, and CUDA kernels. Eight rejected readings above the displayed range are omitted from the plot.}
    \label{fig:long_horizon}
    \label{fig:long}
\end{figure*}

\subsection{Industrial deployment and long-horizon cases}
\label{sec:eval-cases}
\label{sec:exp-deploy}

We report three end-to-end industrial deployments spanning model-strategy and training-efficiency optimisation (Tables~\ref{tab:deployment}--\ref{tab:industrial_breakdown} and Figures~\ref{fig:cg_traj}, \ref{fig:long_horizon}).

\paragraph{Candidate-generation task.}
In an industrial candidate-generation task, \amx{} ran a 33-round search optimising primary  metric $A_{\mathrm{cg}}$ under $B_{\mathrm{cg}}^{\mathrm{1}}$ and  $B_{\mathrm{cg}}^{\mathrm{2}}$ guardrails, admitting 16 candidates ($48.5\%$ acceptance rate) across four complementary strategy families (\Cref{fig:cg_traj} and Table~\ref{tab:cg_breakdown}), yielding a cumulative improvement of \(143.5\%\) in \(A_{\mathrm{cg}}\).

\textbf{Data}: data augmentation and anomalous data filtering yielded a cumulative gain of 45.6\% in \(A_{\mathrm{cg}}\); 
\textbf{Sampling}: in-batch negative expansion and sampling-weight modification yielded 20.5\% in \(A_{\mathrm{cg}}\); 
\textbf{Loss function}: popularity-prior debiasing combined with auxiliary-loss introduction/adjustment yielded 56.9\% in \(A_{\mathrm{cg}}\); 
\textbf{Training dynamics}: WSD schedule, decay-strategy, and gradient-accumulation optimization yielded 20.5\% in \(A_{\mathrm{cg}}\).

In the online A/B test, the constrained model improved the online exposure metric by $+0.43\%$, the online engagement metric by $+0.45\%$, and the online core business metric by $+2.03\%$, passing launch review and being fully deployed.

\paragraph{Conversion-value modelling task.}

We used $A_{\mathrm{cr}}$ as the primary metric to optimize the conversion-value modelling task. Across five explored strategy families (Table~\ref{tab:industrial_breakdown}a), \amx{} pruned direct objective/weight rewrites, temporal averaging, and feature-slot reuse whose gains fell within training noise, converging on a unified \emph{Bypass Injection} pattern: freezing gradients into the shared multi-vertical backbone and adding bounded, gated logit corrections.
an auxiliary ranking head for Vertical~A and a hierarchically shrunk multi-level historical residual passed launch review.
In the online A/B test (Table~\ref{tab:deployment}), the combined deployment raised offline $A_{\mathrm{cr}}$ by $+19.1\%$ and $+4.56\%$, improved the online efficiency metric by $+85.7\%$ and $+6.4\%$ across Verticals~A and~B, and increased Vertical~A's online conversion metric by $+19.4\%$.

\paragraph{Training-time optimisation task.}
On a production generative-ranking training framework combining multi-channel sequence modelling, attention, MoE, and sparse parameter servers, we minimised recorded daily training time under a strict daily accuracy guardrail $B_{\mathrm{tt}}$ ($\lvert\Delta\rvert \le 10^{-4}$) and identical training sample count (Figure~\ref{fig:long_horizon}).
Each round restored a fixed warm-start checkpoint to prevent weight drift while evolving model, Python framework, and C++/CUDA runtime repositories atomically.
After initial tuning reached $-12.8\%$ by Round~24, the search stalled for 33 rounds (R25--57) with 20 unmeasured trials due to observation overhead, a lingering helper process, and hangs.
Resuming from the R50 checkpoint with diagnostic reflection enabled unlocked CPU/NUMA thread affinity at R58 ($-76.8\,\mathrm{s}$), whereas the unreflected initial run plateaued through R70; two subsequent waves---operator fusion/dead-op pruning and GEMM/MoE kernel optimisations---contributed $61\%$ of the total speedup.
Archived failures directly guided later breakthroughs: after R13 failed on an unregistered BF16 kernel, R112 completed runtime and graph-rewrite support for BF16 GEMM+bias epilogue fusion (eliminating 628 ops for the largest single-round drop of $-330.2\,\mathrm{s}$, $-12.5\%$); similarly, after R22 failed on 3D shapes, R24 narrowed cuBLASLt backward GEMM replacement to 2D BF16/FP16 paths ($-315.0\,\mathrm{s}$, $-6.6\%$).
Across 150 rounds, \amx{} admitted 40 candidates ($26.7\%$; Table~\ref{tab:industrial_breakdown}b), cutting daily training time by $68.0\%$ ($5{,}103.0\,\mathrm{s} \to 1{,}632.4\,\mathrm{s}$, $3.13\times$ throughput at R137) with daily accuracy shifting by only $-2.3 \times 10^{-5}$.

\begin{table*}[t]
\centering
\caption{Cross-strategy attribution of the 16 admitted optimisations in the 33-round industrial candidate-generation search (anonymised metrics; relative gains over Round~0, with shares of total cumulative gain in parentheses).}
\label{tab:cg_breakdown}
\scriptsize
\setlength{\tabcolsep}{4.5pt}
\begin{tabular}{@{}p{3.1cm}p{6.8cm}cccc@{}}
\toprule
\textbf{Optimisation category} & \textbf{Retained features \& mechanisms across admitted rounds} & \textbf{Admitted} & \textbf{$\Delta A_{\mathrm{cg}}$} & \textbf{$\Delta B_{\mathrm{cg}}^{\mathrm{1}}$} & \textbf{$\Delta B_{\mathrm{cg}}^{\mathrm{2}}$} \\
\midrule
Data & Data augmentation and anomalous data filtering & 4 & $+45.6\%$ ($31.8\%$) & $+5.6\%$ & $+57.0\%$ ($37.7\%$) \\
Loss function & Popularity-prior debiasing combined with auxiliary-loss introduction/adjustment & 8  & $+56.9\%$ ($39.7\%$) & $-9.8\%$ & $+40.5\%$ ($26.8\%$) \\
Sampling & In-batch negative expansion and sampling-weight modification & 2 & $+20.5\%$ ($14.3\%$) & $+3.6\%$ & $+26.6\%$ ($17.6\%$) \\
Training dynamics & WSD schedule, decay-strategy, and gradient-accumulation optimization & 2 & $+20.5\%$ ($14.3\%$) & $+3.7\%$ & $+26.9\%$ ($17.8\%$) \\
\midrule
\textbf{Total (33 rounds)} & \textbf{Combined retained candidate-generation model} & \textbf{16/33 ($48.5\%$)} & $\mathbf{+143.5\%}$ & $\mathbf{+3.1\%}$ & $\mathbf{+151.0\%}$ \\
\bottomrule
\end{tabular}
\end{table*}

\begin{table}[t]
\centering
\caption{Production deployment cases (anonymised metrics,
relative to baseline). Conversion-value model in an online
A/B test after launching both retained bypasses;
``--'' denotes not reported.}
\label{tab:deployment}
\label{tab:deploy}
\label{tab:deploy-value}

\scriptsize
\setlength{\tabcolsep}{4pt}
\begin{tabular}{lccc}
\multicolumn{4}{l}{\textit{Conversion-value task}} \\
\toprule
Vertical & Offline $A_{\mathrm{cr}}$ & Online conv. & Online eff. \\
\midrule
Vertical A & $+19.1\%$ & $+19.4\%$ & $+85.7\%$ \\
Vertical B & $+4.56\%$ & -- & $+6.4\%$ \\
\bottomrule
\end{tabular}
\end{table}

\begin{table}[t]
\centering
\caption{Industrial optimisation breakdown.
(a)~Strategy families explored in conversion-value
modelling (``Task CR'').
(b)~Cross-layer attribution of the 40 admitted
optimisations in the 150-round training-time search
(``Task TT'').}
\label{tab:industrial_breakdown}

\scriptsize
\setlength{\tabcolsep}{3.5pt}

\begin{tabular}{@{}p{0.30\columnwidth}p{0.65\columnwidth}@{}}
\multicolumn{2}{l}{\textit{(a) Conversion-value strategy
exploration (``Task CR'')}} \\
\toprule
Strategy family & Outcome \& retained mechanism \\
\midrule
Bypass architecture & \textbf{Admitted:} log-amount ranking head (Vertical~A) \\
Historical residual & \textbf{Admitted:} 3-level shrunk residual (all verticals) \\
Training stability & Multi-run ensemble adopted; weight averaging refuted \\
Loss / sample weights & Ordinal / decomposed heads refuted (no stable gain) \\
Feature reuse & SPU/ID target encodings refuted (within noise) \\
\bottomrule
\end{tabular}

\par\medskip

\resizebox{\columnwidth}{!}{%
\begin{tabular}{lccc}
\multicolumn{4}{l}{\textit{(b) Training-time cross-layer
attribution (``Task TT'', 40/150 admitted)}} \\
\toprule
Optimisation layer & Admitted (examples) & Time saved & Share \\
\midrule
CUDA kernels \& GEMM & 18 (R24, R112, R122) & $-1{,}680.5\,\mathrm{s}$ & $48.4\%$ \\
Op fusion \& graph pruning & 13 (R66, R72, R82, R137) & $-1{,}119.4\,\mathrm{s}$ & $32.3\%$ \\
Scheduling \& multi-GPU & 9 (R6, R58, R99, R130) & $-670.7\,\mathrm{s}$ & $19.3\%$ \\
\midrule
\textbf{Total (kept R137)} & \textbf{40 / 150 ($26.7\%$)} & $\mathbf{-3{,}470.6\,\text{s}}$ & $\mathbf{68.0\%}$ \\
\bottomrule
\end{tabular}%
}
\end{table}

\AddToHook{env/thebibliography/before}{\clearpage}

\section{Related Work}
\label{sec:related-main}

\paragraph{AutoResearch and self-improving agents.}
Recent LLM-based systems automate hypothesis generation, code
implementation, and experimental evaluation~\cite{lu2024aiscientist,yamada2025aiscientistv2,jiang2025aide,toledo2025aira},
while benchmarks such as MLE-bench~\cite{chan2024mlebench}
and MLAgentBench~\cite{huang2024mlagentbench} assess
autonomous ML experimentation.
Self-improving systems further explore the evolution of
agents themselves~\cite{zhang2025dgm,hu2024adas},
as surveyed in~\cite{gao2025selfevolvingsurvey,ren2026selfimprovementsurvey,tie2026autoresearchai}.
\amx{} instead focuses on improving target ML systems
and accumulating experimental experience, extending the
keep-if-better loop~\cite{karpathy2026autoresearch}
by distinguishing fast-evaluation improvements from
verified baseline updates.

\paragraph{Industrial research systems.}
Recent systems address complementary challenges in
industrial AutoResearch.
AgentX automates recommendation experimentation from
proposal generation to guardrail-aware online
evaluation~\cite{agentx2026};
NOVA combines semantic verification, candidate ranking,
and trajectory memory for production architecture
search~\cite{nova2026};
and PEAR progressively evaluates hypothesis-linked
candidates through a confidence-gated verifier
ladder~\cite{pear2026}.
AgentX-Model organises continuing model investigations
through interacting research and model agents~\cite{agentxmodel2026},
while Auto-RecSys supports distributed asynchronous
experimentation and recoverable execution~\cite{autorecsys2026}.
\amx{} focuses on coordinating fast exploration with
delayed verification: it separates a working branch
from a verified baseline, freezes accumulated
improvements for asynchronous staged verification,
and applies parent-version checks and re-verification
to maintain version-consistent promotion.

\paragraph{Evaluator-driven search.}
Evolutionary and tree-search systems optimise executable
artefacts through iterative evaluation and structured
search~\cite{romeraparedes2024funsearch,novikov2025alphaevolve,lange2025shinkaevolve,jiang2025aide,toledo2025aira}.
Arbor~\cite{jin2026arbor} combines persistent
hypothesis-tree refinement with a held-out merge gate
that separates exploratory gains from verified
improvements.
\amx{} retains a single working code lineage within
each exploration period, governs candidate retention
through explicit multi-metric task contracts, and
preserves alternative research directions in
hierarchical experience memory.

\paragraph{Agent reasoning and experience management.}
LLM-based judging supports candidate assessment but
can introduce systematic biases, including
self-preference~\cite{zheng2023judge,panickssery2024selfpref}.
Reflection-based agents reuse feedback from previous
attempts to improve subsequent
decisions~\cite{shinn2023reflexion}.
\amx{} combines multi-expert hypothesis generation
and cross-model proposal assessment with diagnostic
reflection and hierarchical experience consolidation.
It applies context-engineering principles through
progressive disclosure and fresh-session
handoffs~\cite{anthropic2025contextengineering,anthropic2026harnessdesign},
within a program-controlled workflow of specialised
agents~\cite{anthropic2024effectiveagents}.

\paragraph{Metrics and multi-fidelity evaluation.}
Online controlled experiments motivate explicit
evaluation criteria and guardrail
design~\cite{kohavi2020trustworthy},
while Goodhart's law and specification gaming highlight
risks associated with proxy
optimisation~\cite{manheim2018goodhart,krakovna2020specgaming}.
Multi-fidelity methods allocate evaluation resources
across candidate configurations~\cite{jamieson2016successivehalving,li2018hyperband},
and repeated selection can introduce estimation
bias~\cite{lee2018winnerscurse,cawley2010overfitting}.
\amx{} applies these principles to open-ended code
optimisation through level-specific task contracts
and staged verification.
\section{Conclusion}
\label{sec:conclusion}

AutoModelX is a long-horizon AutoResearch framework for
industrial machine learning that separates open-ended
exploration from deterministic, multi-level verification.
By decoupling fast evaluation from asynchronous staged
verification, AutoModelX enables efficient exploration
under explicit task contracts, while hierarchical
experience memory, diagnostic reflection, and recoverable
execution support sustained model iteration.

Experiments across public and industrial tasks demonstrate
its practical value, including a 2.03\% improvement in
an online core business metric and a 68.0\% reduction
in recorded industrial training time. Industrial records
further highlight the importance of verifying fast-evaluation
gains against stronger evidence and diagnosing measurement
and execution bottlenecks during long-horizon search.
These findings motivate treating verification contracts
and diagnostic reflection as first-class components of
industrial AutoResearch.

Future work will investigate search variability, adaptive
budget allocation across verification levels, and
experience transfer across industrial tasks.

\bibliographystyle{IEEEtran}
\bibliography{references}

\begin{thebibliography}{10}
\providecommand{\url}[1]{#1}
\csname url@samestyle\endcsname
\providecommand{\newblock}{\relax}
\providecommand{\bibinfo}[2]{#2}
\providecommand{\BIBentrySTDinterwordspacing}{\spaceskip=0pt\relax}
\providecommand{\BIBentryALTinterwordstretchfactor}{4}
\providecommand{\BIBentryALTinterwordspacing}{\spaceskip=\fontdimen2\font plus
\BIBentryALTinterwordstretchfactor\fontdimen3\font minus \fontdimen4\font\relax}
\providecommand{\BIBforeignlanguage}[2]{{%
\expandafter\ifx\csname l@#1\endcsname\relax
\typeout{** WARNING: IEEEtran.bst: No hyphenation pattern has been}%
\typeout{** loaded for the language `#1'. Using the pattern for}%
\typeout{** the default language instead.}%
\else
\language=\csname l@#1\endcsname
\fi
#2}}
\providecommand{\BIBdecl}{\relax}
\BIBdecl

\bibitem{lu2024aiscientist}
C.~Lu, C.~Lu, R.~T. Lange, J.~Foerster, J.~Clune, and D.~Ha, ``{The {AI} Scientist: Towards Fully Automated Open-Ended Scientific Discovery},'' arXiv:2408.06292, 2024.

\bibitem{yamada2025aiscientistv2}
Y.~Yamada, R.~T. Lange, C.~Lu, S.~Hu, C.~Lu, J.~Foerster, J.~Clune, and D.~Ha, ``{The {AI} Scientist-v2: Workshop-Level Automated Scientific Discovery via Agentic Tree Search},'' arXiv:2504.08066, 2025.

\bibitem{jiang2025aide}
Z.~Jiang, D.~Schmidt, D.~Srikanth, D.~Xu, I.~Kaplan, D.~Jacenko, and Y.~Wu, ``{{AIDE}: {AI}-Driven Exploration in the Space of Code},'' arXiv:2502.13138, 2025.

\bibitem{karpathy2026autoresearch}
A.~Karpathy, ``{autoresearch: {AI} Agents Running Research on Single-{GPU} nanochat Training Automatically},'' GitHub repository, \url{https://github.com/karpathy/autoresearch}, 2026, software repository; accessed 2026-10-06.

\bibitem{tie2026autoresearchai}
G.~Tie, J.~Shi, D.~Song, Y.~Huang, Z.~Sheng, X.~Zhou, D.~Liu, P.~Zhou \emph{et~al.}, ``{{AutoResearch AI}: Towards {AI}-Powered Research Automation for Scientific Discovery},'' arXiv:2605.23204, 2026.

\bibitem{zhang2025dgm}
J.~Zhang, S.~Hu, C.~Lu, R.~Lange, and J.~Clune, ``{Darwin {G}{\"o}del Machine: Open-Ended Evolution of Self-Improving Agents},'' arXiv:2505.22954, 2025.

\bibitem{hu2024adas}
S.~Hu, C.~Lu, and J.~Clune, ``{Automated Design of Agentic Systems},'' arXiv:2408.08435, 2024.

\bibitem{gao2025selfevolvingsurvey}
H.-a. Gao, J.~Geng, W.~Hua, M.~Hu, X.~Juan, H.~Liu, S.~Liu, J.~Qiu \emph{et~al.}, ``{A Survey of Self-Evolving Agents: What, When, How, and Where to Evolve on the Path to Artificial Super Intelligence},'' \emph{Transactions on Machine Learning Research}, 2026.

\bibitem{ren2026selfimprovementsurvey}
Z.~Ren, Y.~Chen, D.~Guo, G.~Rong, T.~Li, R.~B. Xiong, Q.~Lan, W.~Wang \emph{et~al.}, ``{Self-Improvements in Modern Agentic Systems: A Survey},'' arXiv:2607.13104, 2026.

\bibitem{duan2026lastai}
Y.~Duan, Y.~Liu, Z.~Tang, H.~Chen, J.~Zhou, Y.~Liu, B.~Xu, Y.~Wu \emph{et~al.}, ``{The Last {AI} Built by Humans: Toward Genuine Recursive Self-Improvement},'' arXiv:2609.11873v3, 2026.

\bibitem{chan2024mlebench}
\BIBentryALTinterwordspacing
J.~S. Chan, N.~Chowdhury, O.~Jaffe, J.~Aung, D.~Sherburn, E.~Mays, G.~Starace, K.~Liu, L.~Maksin, T.~Patwardhan, L.~Weng, and A.~M{\k{a}}dry, ``{{MLE}-bench: Evaluating Machine Learning Agents on Machine Learning Engineering},'' in \emph{International Conference on Learning Representations (ICLR)}, 2025. [Online]. Available: \url{https://openreview.net/forum?id=6s5uXNWGIh}
\BIBentrySTDinterwordspacing

\bibitem{huang2024mlagentbench}
Q.~Huang, J.~Vora, P.~Liang, and J.~Leskovec, ``{{MLAgentBench}: Evaluating Language Agents on Machine Learning Experimentation},'' in \emph{Proceedings of the 41st International Conference on Machine Learning}, ser. Proceedings of Machine Learning Research, vol. 235.\hskip 1em plus 0.5em minus 0.4em\relax PMLR, 2024, pp. 20\,271--20\,309.

\bibitem{toledo2025aira}
E.~Toledo, K.~Hambardzumyan, M.~Josifoski, R.~Hazra, N.~Baldwin, A.~Audran-Reiss, M.~Kuchnik, D.~Magka \emph{et~al.}, ``{{AI} Research Agents for Machine Learning: Search, Exploration, and Generalization in {MLE-bench}},'' arXiv:2507.02554v2, 2025.

\bibitem{romeraparedes2024funsearch}
B.~Romera-Paredes, M.~Barekatain, A.~Novikov, M.~Balog, M.~P. Kumar, E.~Dupont, F.~J.~R. Ruiz, J.~S. Ellenberg, P.~Wang, O.~Fawzi, P.~Kohli, and A.~Fawzi, ``{Mathematical Discoveries from Program Search with Large Language Models},'' \emph{Nature}, vol. 625, no. 7995, pp. 468--475, 2024.

\bibitem{novikov2025alphaevolve}
A.~Novikov, N.~V{\~u}, M.~Eisenberger, E.~Dupont, P.-S. Huang, A.~Z. Wagner, S.~Shirobokov, B.~Kozlovskii \emph{et~al.}, ``{{AlphaEvolve}: A Coding Agent for Scientific and Algorithmic Discovery},'' arXiv:2506.13131, 2025.

\bibitem{lange2025shinkaevolve}
R.~T. Lange, Y.~Imajuku, and E.~Cetin, ``{{ShinkaEvolve}: Towards Open-Ended and Sample-Efficient Program Evolution},'' arXiv:2509.19349, 2025.

\bibitem{yu2025alpharesearch}
Z.~Yu, K.~Feng, Y.~Zhao, S.~He, X.-P. Zhang, and A.~Cohan, ``{{AlphaResearch}: Accelerating New Algorithm Discovery with Language Models},'' arXiv:2511.08522, 2025.

\bibitem{kohavi2013largescale}
R.~Kohavi, A.~Deng, B.~Frasca, T.~Walker, Y.~Xu, and N.~Pohlmann, ``{Online Controlled Experiments at Large Scale},'' in \emph{Proceedings of the 19th ACM SIGKDD International Conference on Knowledge Discovery and Data Mining}, 2013, pp. 1168--1176.

\bibitem{kohavi2020trustworthy}
R.~Kohavi, D.~Tang, and Y.~Xu, \emph{{Trustworthy Online Controlled Experiments: A Practical Guide to {A/B} Testing}}.\hskip 1em plus 0.5em minus 0.4em\relax Cambridge University Press, 2020.

\bibitem{lee2026metaharness}
Y.~Lee, R.~Nair, Q.~Zhang, K.~Lee, O.~Khattab, and C.~Finn, ``{{Meta-Harness}: End-to-End Optimization of Model Harnesses},'' arXiv:2603.28052, 2026.

\bibitem{agentx2026}
C.~Lao, F.~Pan, G.~Ma, H.~Li, H.~Lin, J.~Shi, K.~Zhao, K.~Gai \emph{et~al.}, ``{{AgentX}: Towards Agent-Driven Self-Iteration of Industrial Recommender Systems},'' arXiv:2606.26859v2, 2026.

\bibitem{nova2026}
S.~Liu, L.~Fang, Y.~Sun, S.~Huang, Q.~Luo, X.~Chen, D.~Liu, C.~Ma \emph{et~al.}, ``{{NOVA}: A Verification-Aware Agent Harness for Architecture Evolution in Industrial Recommender Systems},'' arXiv:2606.27243v1, 2026.

\bibitem{pear2026}
Y.~Wang, S.~Zhu, F.~Xiong, Y.~Yang, Y.~Huang, K.~Wu, Y.~Wang, W.~Meng, and Y.~Gong, ``{{PEAR}: Progressive Evidence-Based {AutoResearch} for Industrial Search Systems},'' arXiv:2609.35031v1, 2026.

\bibitem{agentxmodel2026}
S.~Yang, Z.~Zhuang, C.~Lao, P.~Xu, H.~Xu, Y.~Huang, H.~Gao, G.~Wang \emph{et~al.}, ``{Advancing Model Research in {AgentX}: Long-Horizon Autonomy for Industrial Recommender Systems},'' arXiv:2609.30001v1, 2026.

\bibitem{autorecsys2026}
M.~Li, D.~Li, X.~Ning, B.~Sun, R.~Li, Y.~Zhang, S.~Gong, X.~Cao \emph{et~al.}, ``{{Auto-RecSys}: Harnessing Autonomous Research Agents for Industry-Scale Recommender System},'' arXiv:2609.10922v1, 2026.

\bibitem{manheim2018goodhart}
D.~Manheim and S.~Garrabrant, ``{Categorizing Variants of {G}oodhart's Law},'' arXiv:1803.04585, 2018.

\bibitem{krakovna2020specgaming}
V.~Krakovna, J.~Uesato, V.~Mikulik, M.~Rahtz, T.~Everitt, R.~Kumar, Z.~Kenton, J.~Leike, and S.~Legg, ``{Specification Gaming: The Flip Side of {AI} Ingenuity},'' DeepMind blog, 21 April 2020, \url{https://deepmind.google/blog/specification-gaming-the-flip-side-of-ai-ingenuity/}, 2020, accessed 2026-10-06.

\bibitem{anthropic2024effectiveagents}
E.~Schluntz and B.~Zhang, ``{Building Effective {AI} Agents},'' \url{https://www.anthropic.com/engineering/building-effective-agents}, Anthropic, Dec. 2024, published Dec 19, 2024. Accessed 2026-10-10.

\bibitem{openai2025agentssdk}
{OpenAI}, ``{Agent Orchestration},'' \url{https://openai.github.io/openai-agents-python/multi_agent/}, OpenAI, 2026, openAI Agents SDK documentation; Accessed 2026-10-10.

\bibitem{googleadk2025workflow}
{Google}, ``{Template Agent Workflows},'' \url{https://adk.dev/agents/workflow-agents/}, Google, 2026, {Agent} Development Kit ({ADK}) documentation; Accessed 2026-10-10.

\bibitem{jamieson2016successivehalving}
K.~Jamieson and A.~Talwalkar, ``{Non-stochastic Best Arm Identification and Hyperparameter Optimization},'' in \emph{Proceedings of the 19th International Conference on Artificial Intelligence and Statistics}, ser. Proceedings of Machine Learning Research, vol.~51.\hskip 1em plus 0.5em minus 0.4em\relax PMLR, 2016, pp. 240--248.

\bibitem{li2018hyperband}
L.~Li, K.~Jamieson, G.~DeSalvo, A.~Rostamizadeh, and A.~Talwalkar, ``{Hyperband: A Novel Bandit-Based Approach to Hyperparameter Optimization},'' \emph{Journal of Machine Learning Research}, vol.~18, no. 185, pp. 1--52, 2018.

\bibitem{jin2026arbor}
J.~Jin, Y.~Hu, K.~Qiu, Q.~Dai, C.~Luo, G.~Dong, X.~Li, T.~Zhao \emph{et~al.}, ``{Toward Generalist Autonomous Research via Hypothesis-Tree Refinement},'' arXiv:2606.11926v1, 2026.

\bibitem{anthropic2025skills}
B.~Zhang, K.~Lazuka, and M.~Murag, ``{Equipping Agents for the Real World with Agent Skills},'' \url{https://www.anthropic.com/engineering/equipping-agents-for-the-real-world-with-agent-skills}, Anthropic, Oct. 2025, published Oct 16, 2025. Accessed 2026-10-10.

\bibitem{beurerkellner2025designpatterns}
L.~Beurer-Kellner, B.~Buesser, A.-M. Cre{\c{t}}u, E.~Debenedetti, D.~Dobos, D.~Fabian, M.~Fischer, D.~Froelicher \emph{et~al.}, ``{Design Patterns for Securing {LLM} Agents against Prompt Injections},'' arXiv:2506.08837v3, 2025.

\bibitem{anthropic2025contextengineering}
P.~Rajasekaran, E.~Dixon, C.~Ryan, and J.~Hadfield, ``{Effective Context Engineering for {AI} Agents},'' \url{https://www.anthropic.com/engineering/effective-context-engineering-for-ai-agents}, Anthropic, Sep. 2025, published Sep 29, 2025. Accessed 2026-10-10.

\bibitem{anthropic2026harnessdesign}
P.~Rajasekaran, ``{Harness Design for Long-Running Application Development},'' \url{https://www.anthropic.com/engineering/harness-design-long-running-apps}, Anthropic, Mar. 2026, published Mar 24, 2026. Accessed 2026-10-10.

\bibitem{zheng2023judge}
L.~Zheng, W.-L. Chiang, Y.~Sheng, S.~Zhuang, Z.~Wu, Y.~Zhuang, Z.~Lin, Z.~Li \emph{et~al.}, ``{Judging {LLM}-as-a-Judge with {MT-Bench} and {Chatbot Arena}},'' arXiv:2306.05685v4, 2023, neurIPS 2023 Datasets and Benchmarks Track.

\bibitem{panickssery2024selfpref}
A.~Panickssery, S.~R. Bowman, and S.~Feng, ``{{LLM} Evaluators Recognize and Favor Their Own Generations},'' arXiv:2404.13076v1, 2024.

\bibitem{shinn2023reflexion}
N.~Shinn, F.~Cassano, E.~Berman, A.~Gopinath, K.~Narasimhan, and S.~Yao, ``{Reflexion: Language Agents with Verbal Reinforcement Learning},'' arXiv:2303.11366v4, 2023.

\bibitem{lee2018winnerscurse}
M.~R. Lee and M.~Shen, ``{Winner's Curse: Bias Estimation for Total Effects of Features in Online Controlled Experiments},'' in \emph{Proceedings of the 24th ACM SIGKDD International Conference on Knowledge Discovery \& Data Mining}, 2018, pp. 491--499.

\bibitem{cawley2010overfitting}
G.~C. Cawley and N.~L.~C. Talbot, ``{On Over-fitting in Model Selection and Subsequent Selection Bias in Performance Evaluation},'' \emph{Journal of Machine Learning Research}, vol.~11, no.~70, pp. 2079--2107, 2010.

\end{thebibliography}

\end{document}